\pdfoutput=1
\documentclass[10pt,a4paper]{extarticle}
\usepackage[T1]{fontenc}
\usepackage[utf8]{inputenc}
\usepackage[a4paper,left=25mm,right=25mm,top=24mm,bottom=26mm,headheight=19pt]{geometry}
\usepackage{amsthm}
\usepackage{XCharter}
\usepackage[charter,bigdelims,vvarbb,scaled=1.05]{newtxmath}
\usepackage[semibold,scaled=0.97]{sourcesanspro}
\usepackage[scaled=0.95,varqu]{inconsolata}
\AtBeginDocument{\ttfamily\normalfont\DeclareFontShape{T1}{zi4}{m}{it}{<->ssub*zi4/m/n}{}}
\usepackage[protrusion=true,expansion=true,tracking=false]{microtype}
\usepackage{mathtools,bm}
\usepackage{booktabs,longtable,multirow,array,tabularx,colortbl}
\usepackage[table]{xcolor}
\usepackage{graphicx}
\usepackage{enumitem}
\usepackage{needspace}
\usepackage{titlesec}
\usepackage{fancyhdr}
\usepackage[most]{tcolorbox}
\usepackage{fontawesome5}
\usepackage{listings}
\usepackage[numbers,sort&compress]{natbib}
\usepackage[font={small},labelfont={bf,sf,color=deep},labelsep=period,skip=6pt]{caption}
\usepackage{pgfplots,pgfplotstable}
\pgfplotsset{compat=1.18}
\usepgfplotslibrary{groupplots,fillbetween}
\usetikzlibrary{arrows.meta,positioning,calc,fit,backgrounds,shapes.geometric,decorations.pathreplacing,decorations.pathmorphing}
\usepackage{xurl}
\usepackage[hidelinks]{hyperref}
\usepackage[capitalise,nameinlink]{cleveref}

\definecolor{deep}{HTML}{1D4ED8}
\definecolor{mid}{HTML}{2563EB}
\definecolor{brick}{HTML}{C2410C}
\definecolor{slate}{HTML}{475569}
\definecolor{ink}{HTML}{0F172A}
\definecolor{mist}{HTML}{E2E8F0}
\definecolor{ourrow}{HTML}{E8EFFD}
\colorlet{better}{mid}
\colorlet{worse}{brick}
\hypersetup{colorlinks=true,linkcolor=deep,citecolor=deep,urlcolor=deep,pdftitle={TydFlow 1.0},pdfauthor={Guanqiao Chen, Weiwei Jiang, Yusen Zheng, Qian Lin, Tianyu Shi, Chunhui Wang}}
\color{ink}

\titleformat{\section}{\sffamily\bfseries\Large\color{deep}}{\thesection}{0.6em}{}
\titleformat{\subsection}{\sffamily\bfseries\large\color{ink}}{\thesubsection}{0.6em}{}
\titleformat{\paragraph}[runin]{\sffamily\bfseries\normalsize\color{ink}}{}{0pt}{}[.]
\titlespacing*{\section}{0pt}{15pt plus 3pt minus 2pt}{6pt}
\titlespacing*{\subsection}{0pt}{11pt plus 2pt minus 2pt}{4pt}
\titlespacing*{\paragraph}{0pt}{6pt plus 2pt minus 1pt}{0.6em}
\setlist{leftmargin=1.5em,itemsep=2.5pt,topsep=2pt,parsep=0pt}
\renewcommand{\headrulewidth}{0.4pt}
\renewcommand{\headrule}{\hbox to\headwidth{\color{mist}\leaders\hrule height \headrulewidth\hfill}}
\makeatletter
\newcommand{\firstpagenote}[1]{\begingroup\renewcommand{\@makefntext}[1]{\noindent\footnotesize\sffamily\color{slate}##1}\NoHyper\footnotetext{#1}\endNoHyper\endgroup}
\makeatother
\renewcommand{\footnoterule}{\kern-4pt{\color{mist}\hrule width\textwidth height 0.4pt}\kern3.6pt}
\newtheoremstyle{rep}{6pt}{6pt}{\itshape}{}{\sffamily\bfseries\color{deep}}{.}{0.5em}{}
\theoremstyle{rep}
\newtheorem{proposition}{Proposition}
\newtheorem{lemma}{Lemma}

\newcommand{\R}{\mathbb{R}}
\newcommand{\ev}{\mathrm{e}}
\newcommand{\od}{\mathrm{o}}
\newcommand{\sfs}{\sffamily\scriptsize}
\newcommand{\sft}{\sffamily\tiny}

\newcommand{\sftick}[1]{\ifdim#1pt<0pt\textminus\pgfmathparse{abs(#1)}\pgfmathprintnumber[assume math mode=true]{\pgfmathresult}\else\pgfmathprintnumber[assume math mode=true]{#1}\fi}
\pgfplotsset{
  rep/.style={xticklabel={\sftick{\tick}},yticklabel={\sftick{\tick}},
    axis line style={slate!60,line width=0.4pt},tick style={slate!60,line width=0.4pt},
    tick label style={font=\sfs,color=slate},label style={font=\sffamily\footnotesize,color=ink},title style={font=\sffamily\bfseries\footnotesize,color=ink},
    grid style={mist,line width=0.35pt},legend style={font=\sfs,draw=none,fill=none,text=ink},axis on top=false,scaled ticks=false},
}
\newcommand{\nBoardModels}{211}
\newcommand{\nBoardAll}{215}
\newcommand{\nBoardYes}{115}
\newcommand{\nBoardYesAll}{119}
\newcommand{\nNConfig}{97}
\newcommand{\nNData}{28}
\newcommand{\nTinyMASE}{0.6666}
\newcommand{\nTinyCRPS}{0.4526}
\newcommand{\nTinyRank}{65.9}

\newcommand{\nTinyPlace}{17}

\newcommand{\nTinyParams}{18.9}

\newcommand{\nMiniMASE}{0.6597}
\newcommand{\nMiniCRPS}{0.4492}
\newcommand{\nMiniRank}{56.7}

\newcommand{\nMiniPlace}{11}

\newcommand{\nMiniParams}{52.8}

\newcommand{\nSmallMASE}{0.6565}
\newcommand{\nSmallCRPS}{0.4472}
\newcommand{\nSmallRank}{54.7}

\newcommand{\nSmallPlace}{7}

\newcommand{\nSmallParams}{135.1}

\newcommand{\nBaseMASE}{0.6489}
\newcommand{\nBaseCRPS}{0.4415}
\newcommand{\nBaseRank}{47.8}

\newcommand{\nBasePlace}{4}

\newcommand{\nBaseParams}{315.7}

\newcommand{\nCThreeBaseParams}{473}

\newcommand{\nCThreeSmallParams}{156}

\newcommand{\nCThreeMiniParams}{46.4}

\newcommand{\nCThreeTinyParams}{24.7}

\newcommand{\nTitanMASE}{0.6530}

\newcommand{\nTinyVsTimesFMCRPSAbs}{0.7}
\newcommand{\nTinyVsTimesFMParams}{17.5}
\newcommand{\nTinyVsCThreeTinyParams}{24}
\newcommand{\nBaseVsCThreeLargeParams}{4.8}

\newcommand{\nAltMASE}{0.6523}
\newcommand{\nAltCRPS}{0.4434}
\newcommand{\nAltValid}{0.0}
\newcommand{\nAltValidSe}{0.3}
\newcommand{\nParetoSizes}{Tiny, Mini and Base}

\newcommand{\nBdUniRestBase}{0.631}
\newcommand{\nBdUniRestCThreeLarge}{0.622}

\newcommand{\nRawBirthsSmall}{0.47}
\newcommand{\nRawBirthsCThreeSmall}{0.89}

\newcommand{\nRawDailyBase}{3.09}

\newcommand{\nRawDailyCThreeBase}{7.40}

\newcommand{\nBdUniBase}{0.634}

\newcommand{\nBdUniCThreeLarge}{0.639}
\newcommand{\nBdUniN}{54}

\newcommand{\nBdShortBase}{0.621}

\newcommand{\nTinyHeatBetter}{18}
\newcommand{\nMiniHeatBetter}{13}

\newcommand{\nHeatGroups}{22}
\newcommand{\nMaxVariates}{21}

\newcommand{\nTinyCThreeWins}{63}
\newcommand{\nTinyCThreeDiffAbs}{1.5}

\newcommand{\nBaseLargeDiffAbs}{1.8}

\newcommand{\nMiniTinyWins}{74}
\newcommand{\nMiniTinyDiffAbs}{1.0}

\newcommand{\nSmallMiniWins}{60}
\newcommand{\nSmallMiniDiffAbs}{0.5}

\newcommand{\nBaseSmallWins}{69}
\newcommand{\nBaseSmallDiffAbs}{1.2}

\newcommand{\nAnatomyTen}{+29}
\newcommand{\nAnatomyNTen}{6}
\newcommand{\nAnatomyTenAbs}{29}
\newcommand{\nAnatomyRestMean}{0.0}

\newcommand{\nAnatomyRestMedianAbs}{1.3}
\newcommand{\nAnatomyRestWins}{31}
\newcommand{\nAnatomyNRest}{91}
\newcommand{\nAnatomyBestA}{$-$67}
\newcommand{\nAnatomyBestB}{$-$48}
\newcommand{\nAnatomyWorst}{+78}

\newcommand{\nTenBase}{0.737}
\newcommand{\nTenLarge}{0.549}

\newcommand{\nTenTiny}{0.759}
\newcommand{\nTenCThreeTiny}{0.734}
\newcommand{\nSeedRMS}{0.6}

\newcommand{\nSeedPairs}{7}

\newcommand{\nAblSynSameAbs}{2.4}
\newcommand{\nAblSynSameBetter}{16}

\newcommand{\nAblSynLongAbs}{0.3}

\newcommand{\nAblGiftAbs}{1.4}

\newcommand{\nAblShortAbs}{0.7}

\newcommand{\nAblLongAbs}{0.5}

\newcommand{\nAblSteps}{$-$0.4}

\newcommand{\nAblHeads}{+3.0}

\newcommand{\nSolarFamilyAbs}{3.4}
\newcommand{\nSolarN}{8}

\newcommand{\nCityFamilyAbs}{10}
\newcommand{\nCityN}{4}

\newcommand{\nEqError}{0}
\newcommand{\nEqControl}{0.34}
\newcommand{\nEqChecks}{5}
\newcommand{\nEqSeries}{16}
\newcommand{\nEqHistory}{512}
\newcommand{\nEqHorizon}{48}
\newcommand{\nEqDecoded}{8{,}192}
\newcommand{\nEqGap}{5.1\times 10^{-3}}
\newcommand{\nEqClamp}{0.37}

\newcommand{\nKoNoMemoryAbs}{4.7}
\newcommand{\nKoNoMemoryWorse}{79}

\newcommand{\nKoOnlyEightAbs}{0.8}

\newcommand{\nKoOnlySixteenAbs}{0.5}

\newcommand{\nKoOnlyThirtytwoAbs}{1.2}

\newcommand{\nKoSeparateSeriesAbs}{1.2}

\newcommand{\nCopyMean}{28}

\newcommand{\nCopyElectricity}{46}
\newcommand{\nCopySolar}{51}
\newcommand{\nCopySeattle}{23}

\newcommand{\nCopyWeekTinyOn}{0.19}

\newcommand{\nCopyWeekTinyOff}{0.51}

\newcommand{\nCopySeries}{32}
\newcommand{\nCopyHorizon}{96}
\newcommand{\nFoundDay}{97}

\newcommand{\nAttnTiny}{0.59}

\newcommand{\nAttnBase}{0.12}

\newcommand{\nSpeedSeries}{32}
\newcommand{\nSpeedHistory}{2{,}048}
\newcommand{\nSpeedHorizon}{96}
\newcommand{\nTinySpeed}{112}

\newcommand{\nBaseSpeed}{27}
\newcommand{\nStepsSmall}{14{,}000}
\newcommand{\nStepsBase}{20{,}000}
\newcommand{\nStepsDecay}{4{,}000}
\newcommand{\nTokensSmall}{1.38}

\newcommand{\nGiftShare}{12.5}
\newcommand{\nLrWidth}{0.54}
\newcommand{\nShareSim}{15}
\newcommand{\nSmixShare}{70}
\newcommand{\nRepShare}{30}
\newcommand{\nSpanShare}{50}
\newcommand{\nWarmSteps}{2{,}000}
\newcommand{\nWeightDecay}{0.01}
\newcommand{\nEma}{0.9995}
\newcommand{\nBatchTokens}{98{,}304}
\newcommand{\nWinMin}{192}
\newcommand{\nWinMax}{16{,}384}
\newcommand{\nShortShare}{2.7}
\newcommand{\nWindowList}{$P=8$: 192, 768, 3{,}072, 8{,}192; $P=16$: 256, 1{,}536, 4{,}096, 8{,}192; $P=32$: 3{,}072, 9{,}216, 16{,}384}
\newcommand{\nExcludedNames}{8}
\newcommand{\nGiftShort}{60}
\newcommand{\nSmixLimit}{30}
\newcommand{\nAggShare}{20}
\newcommand{\nLossClip}{12}
\newcommand{\nLossOffset}{32}
\newcommand{\nCapFine}{8{,}192}
\newcommand{\nCapCoarse}{16{,}384}
\newcommand{\nCalPatches}{21}

\newcommand{\nBaseGiftLow}{6.5}
\newcommand{\nBaseGiftHigh}{13}
\newcommand{\nDataSources}{230}
\newcommand{\nDataPoints}{35.6}

\newcommand{\nLeakYearly}{7.3}
\newcommand{\nLeakRemoved}{7}
\newcommand{\nLeakPlants}{137}

\newcommand{\nSmixGain}{1.3}
\newcommand{\nScanMax}{0.35}
\newcommand{\nBirthsOurs}{1994 to 2014}
\newcommand{\nBirthsBench}{1969 to 1988}
\newcommand{\nEeaStart}{2019}
\newcommand{\nCopyTrainSmall}{5}
\newcommand{\nCopyTrainMini}{0.3}
\newcommand{\nGiftZero}{8}

\begin{document}
\thispagestyle{empty}

\begin{center}
{\sffamily\bfseries\fontsize{24}{28}\selectfont\color{deep} TydFlow 1.0\par}
\vspace{5pt}
{\sffamily\bfseries\fontsize{14.2}{18}\selectfont Sign-Equivariant Multi-Resolution Causal State Models\\ with Non-Parametric Series Memory for Universal Time-Series Forecasting\par}
\vspace{9pt}
{\fontsize{11}{14}\selectfont Guanqiao~Chen\textsuperscript{1}, Weiwei~Jiang\textsuperscript{2}, Yusen~Zheng\textsuperscript{2}, Qian~Lin\textsuperscript{3}, Tianyu~Shi\textsuperscript{4,$\dagger$}, Chunhui~Wang\textsuperscript{2,$\dagger$}}\\[8pt]
{\sffamily\small
\href{https://github.com/GuanqiaoChen/TydFlow}{\faGithub\;\,Code and evaluation}\qquad
\href{https://huggingface.co/chenguanqiao55/TydFlow-1.0}{\faDownload\;\,Weights}\qquad
\href{https://github.com/GuanqiaoChen/TydFlow/releases/tag/v1.0}{\faTag\;\,Release v1.0}\qquad
\textcolor{slate}{\faBalanceScale\;\,Apache-2.0}}
\end{center}
\firstpagenote{\textsuperscript{1}New York University.\enspace \textsuperscript{2}Effyic Technology Co., Ltd.\enspace \textsuperscript{3}The University of Hong Kong.\enspace \textsuperscript{4}McGill University.\\
Email: chenguanqiao55@gmail.com.\enspace \textsuperscript{$\dagger$}Corresponding authors: tianyu.shi3@mcgill.ca, wangch2017@gsm.pku.edu.cn.}
\vspace{-3pt}

\begin{tcolorbox}[enhanced,colback=mist!28,colframe=mist!28,arc=4pt,boxrule=0pt,left=10pt,right=10pt,top=7pt,bottom=8pt,borderline west={2.6pt}{0pt}{deep}]
{\sffamily\bfseries\color{deep}Abstract}\quad
A mirrored series deserves the mirrored forecast, quantiles must not cross, the right temporal resolution differs from series to series, and a long cycle is often best predicted by copying it.
General sequence models have to learn these facts from data. TydFlow 1.0 builds them into one causal transformer.
Every hidden state has an even and an odd half, which makes the forecast exactly equivariant to a change of sign and its quantiles ordered by construction.
One set of weights reads the history in patches of 8, 16 and 32 steps, treats the future as missing patches, and fuses the three readings by the width of their own prediction bands.
A causal memory without parameters offers earlier cycles and calendar partners as values that the output layer can copy.
We pretrain four sizes from \nTinyParams M to \nBaseParams M parameters on \nDataPoints\ billion public observations, without randomly generated series, a teacher model or an ensemble of networks.
On the \nNConfig\ configurations of GIFT-Eval, TydFlow-1.0-Base reaches a MASE of \nBaseMASE\ and a CRPS of \nBaseCRPS, fourth place among \nBoardYesAll\ entries with public replication code on the December 2026 leaderboard snapshot (submission under review).
TydFlow-1.0-Tiny ranks above Chronos-3 Tiny with \nTinyVsCThreeTinyParams\% fewer parameters, and above the zero-shot model TimesFM-3 at less than one seventeenth of its size.
Weights, inference code and the complete evaluation are public.
\end{tcolorbox}

\vspace{1pt}
\newcommand{\sizecard}[6]{\begin{tcolorbox}{\sffamily\bfseries\color{deep}#1\vphantom{il}}\hfill{\sffamily\scriptsize\color{slate}#2M}\\[2pt]{\sffamily\bfseries\Large #3}\;{\sffamily\scriptsize\color{slate}MASE}\\[0pt]{\sffamily\bfseries\large #4}\;{\sffamily\scriptsize\color{slate}CRPS}\\[1pt]{\sffamily\scriptsize place #5, mean rank #6}\end{tcolorbox}}%
\begin{tcbraster}[raster columns=4,raster column skip=6pt,raster equal height,enhanced,colback=white,colframe=mist,boxrule=0.8pt,arc=4pt,left=7pt,right=5pt,top=5pt,bottom=5pt]
\sizecard{Tiny}{\nTinyParams}{\nTinyMASE}{\nTinyCRPS}{\nTinyPlace}{\nTinyRank}%
\sizecard{Mini}{\nMiniParams}{\nMiniMASE}{\nMiniCRPS}{\nMiniPlace}{\nMiniRank}%
\sizecard{Small}{\nSmallParams}{\nSmallMASE}{\nSmallCRPS}{\nSmallPlace}{\nSmallRank}%
\sizecard{Base}{\nBaseParams}{\nBaseMASE}{\nBaseCRPS}{\nBasePlace}{\nBaseRank}%
\end{tcbraster}
{\sffamily\scriptsize\color{slate}\vspace{-2pt}
GIFT-Eval, all \nNConfig\ configurations. MASE and CRPS are relative to Seasonal Naive, lower is better. Places refer to the default view of the public leaderboard on 28 December 2026 with all four sizes entered, computed with the leaderboard's own code; the entry itself is under review.\par}

\section{Introduction}
\label{sec:intro}

Forecasting has moved from one model per data set to one model for all of them. Chronos \citep{chronos,chronos2,chronos3}, TimesFM \citep{timesfm,timesfm3}, Moirai \citep{moirai,moirai2}, Toto \citep{toto1,toto,toto2}, Timestral \citep{timestral} and TimeH2O \citep{timeh2o} train a transformer once and forecast series they have never seen. Most of their progress came from more data and more parameters around a network that differs little from a language model \citep{generic}. Series, however, differ from text in ways that are known in advance. We see three places where a generic transformer spends parameters on facts that could be given.

\paragraph{Sign and order} The sign of a series is a convention. Profit is negative loss, and a temperature anomaly can be counted from either side. If $x$ has the forecast $F(x)$, then $-x$ should have $-F(x)$ with upper and lower quantiles exchanged. A standard network satisfies this only approximately, and separately predicted quantiles can cross.

\paragraph{Resolution} A patch size fixes what one token can see. Short patches keep detail and cost context, long patches reach far and blur peaks. The best choice changes with the sampling rate, the horizon and the individual series, yet most models commit to one.

\paragraph{Exact repetition} Much of the predictable part of a series is a copy: the same hour last week, the same week last year. Attention can learn to copy, but in our tests a small network does it poorly and worse as the period grows (\cref{sec:memory}). The value that should be copied has usually been observed, and no parameter is needed to store it.

\paragraph{Our approach} TydFlow 1.0 answers each point with structure instead of data. We contribute:
\begin{enumerate}
\item \textbf{A parity-split causal transformer.} Every layer keeps an even and an odd half of the state apart. The forecast is exactly equivariant to a change of sign and its quantiles never cross, for all parameter values (\cref{prop:main}). On a CPU the measured mirror error is $\nEqError$, bit for bit.
\item \textbf{One set of weights for three resolutions.} The future is a run of missing patches, so the network handles gaps and horizons in the same way. It reads each history with patches of 8, 16 and 32 steps and fuses the readings by their own uncertainty.
\item \textbf{A causal series memory without parameters.} Earlier cycles, long averages over cycles and six calendar partners are offered to the output layer as raw values, each with a rating of how well it has predicted the past.
\item \textbf{An open family and its evidence.} Four sizes from \nTinyParams M to \nBaseParams M parameters, pretrained on public data without generated series or a teacher, evaluated on all of GIFT-Eval \citep{gifteval}, together with the training experiments that worked and those that did not.
\end{enumerate}

\begin{figure}[t]
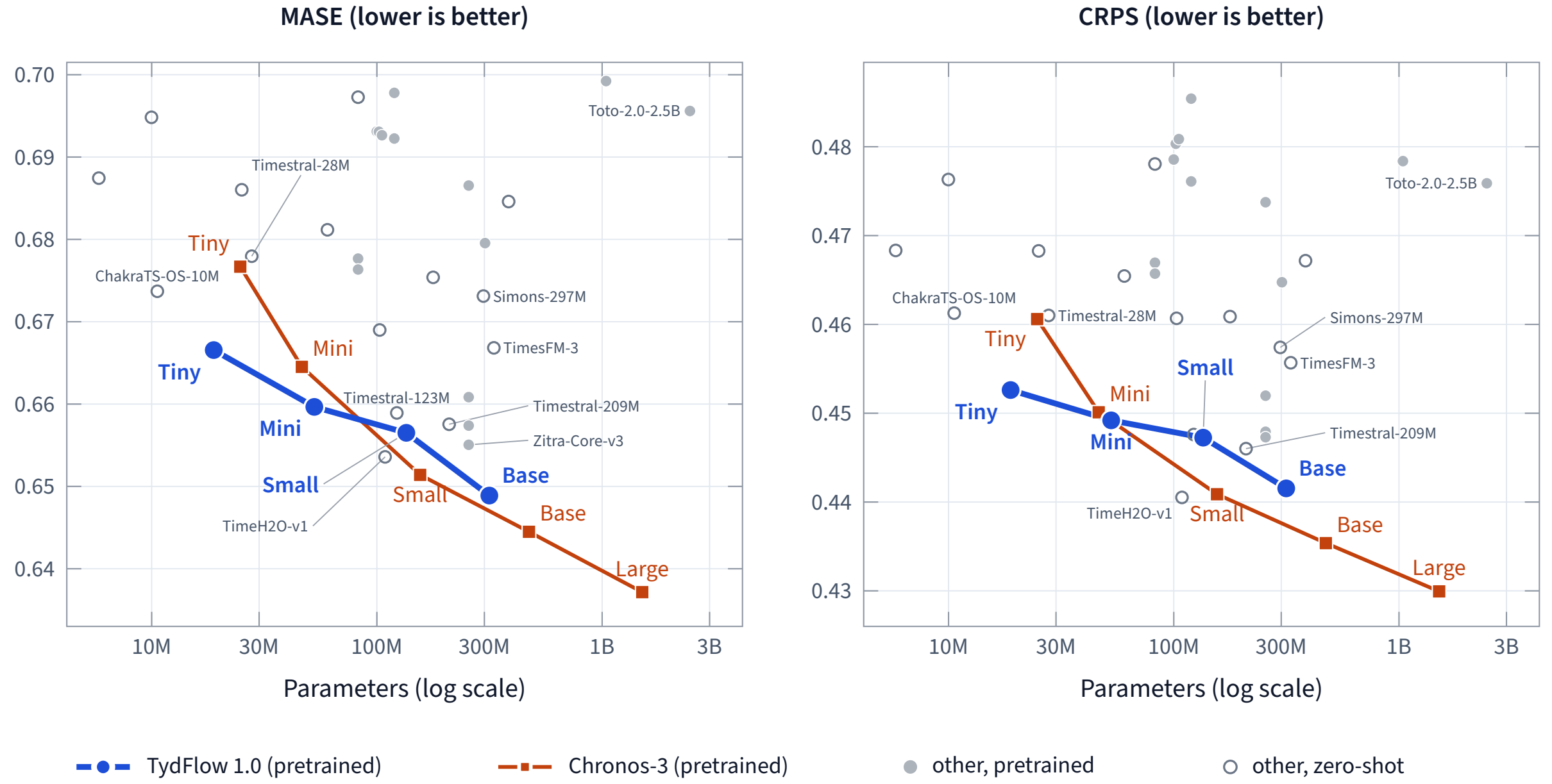

\centering
\begin{tikzpicture}
\tikzset{labours/.style={font=\sffamily\bfseries\scriptsize,text=deep,inner sep=3.5pt},labchronos/.style={font=\sfs,text=brick,inner sep=3pt},labother/.style={font=\sft,text=slate,inner sep=2.6pt}}
\begin{groupplot}[rep,group style={group size=2 by 1,horizontal sep=1.25cm},width=8.55cm,height=7.4cm,xmode=log,xmin=4.2,xmax=4200,grid=major,
  xtick={10,30,100,300,1000,3000},xticklabels={10M,30M,100M,300M,1B,3B},minor tick style={draw=none},xlabel={Parameters (log scale)},
  yticklabel style={/pgf/number format/fixed,/pgf/number format/precision=2,/pgf/number format/fixed zerofill}]
\nextgroupplot[title={MASE (lower is better)},ymin=0.633,ymax=0.7015,ytick={0.64,0.65,0.66,0.67,0.68,0.69,0.70}]
\addplot[only marks,mark=*,mark size=1.7pt,mark options={fill=slate!45,draw=white,line width=0.3pt}] table[x=params,y=MASE,col sep=comma]{figures/data/frontier_other_pretrained.csv};
\addplot[only marks,mark=o,mark size=1.7pt,mark options={draw=slate!80,line width=0.6pt}] table[x=params,y=MASE,col sep=comma]{figures/data/frontier_other_zero-shot.csv};
\addplot[brick,line width=1.1pt,mark=square*,mark size=2pt,mark options={fill=brick,draw=white,line width=0.4pt}] table[x=params,y=MASE,col sep=comma]{figures/data/frontier_chronos.csv};
\addplot[deep,line width=1.7pt,mark=*,mark size=2.9pt,mark options={fill=deep,draw=white,line width=0.6pt}] table[x=params,y=MASE,col sep=comma]{figures/data/frontier_ours.csv};
\input{figures/data/frontier_labels_mase}
\nextgroupplot[title={CRPS (lower is better)},ymin=0.426,ymax=0.4895,ytick={0.43,0.44,0.45,0.46,0.47,0.48}]
\addplot[only marks,mark=*,mark size=1.7pt,mark options={fill=slate!45,draw=white,line width=0.3pt}] table[x=params,y=CRPS,col sep=comma]{figures/data/frontier_other_pretrained.csv};
\addplot[only marks,mark=o,mark size=1.7pt,mark options={draw=slate!80,line width=0.6pt}] table[x=params,y=CRPS,col sep=comma]{figures/data/frontier_other_zero-shot.csv};
\addplot[brick,line width=1.1pt,mark=square*,mark size=2pt,mark options={fill=brick,draw=white,line width=0.4pt}] table[x=params,y=CRPS,col sep=comma]{figures/data/frontier_chronos.csv};
\addplot[deep,line width=1.7pt,mark=*,mark size=2.9pt,mark options={fill=deep,draw=white,line width=0.6pt}] table[x=params,y=CRPS,col sep=comma]{figures/data/frontier_ours.csv};
\input{figures/data/frontier_labels_crps}
\end{groupplot}
\begin{scope}[font=\sfs,text=ink]
\coordinate (L) at ($(group c1r1.south west)+(0.1,-1.45)$);
\draw[deep,line width=1.7pt] (L) -- ++(0.55,0) node[midway,circle,fill=deep,draw=white,inner sep=1.9pt]{}; \node[anchor=west] at ($(L)+(0.6,0)$) {TydFlow 1.0 (pretrained)};
\draw[brick,line width=1.1pt] ($(L)+(4.35,0)$) -- ++(0.55,0) node[midway,rectangle,fill=brick,draw=white,inner sep=1.7pt]{}; \node[anchor=west] at ($(L)+(4.95,0)$) {Chronos-3 (pretrained)};
\node[circle,fill=slate!45,inner sep=1.4pt] at ($(L)+(8.6,0)$) {}; \node[anchor=west] at ($(L)+(8.7,0)$) {other, pretrained};
\node[circle,draw=slate!80,line width=0.6pt,inner sep=1.3pt] at ($(L)+(11.9,0)$) {}; \node[anchor=west] at ($(L)+(12.0,0)$) {other, zero-shot};
\end{scope}
\end{tikzpicture}
\caption{\textbf{TydFlow is strongest where parameters are scarce.} Error on the \nNConfig\ GIFT-Eval configurations against model size, relative to Seasonal Naive. Shown are the single models of the default leaderboard view with a published parameter count and a MASE below 0.70. Zero-shot models were trained without the benchmark's training split, a stricter protocol than ours. Zitra-Titan-3.5 \citep{zitra} (MASE \nTitanMASE) publishes no parameter count.}
\label{fig:frontier}
\end{figure}

\Cref{fig:frontier} shows the outcome. TydFlow-1.0-Base has the third lowest MASE of the default leaderboard view and is the first entry behind the three largest Chronos-3 models. The advantage of the design is clearest at small sizes: Tiny and Mini have lower MASE and CRPS than the Chronos-3 models of the same name.

\section{Architecture}
\label{sec:arch}

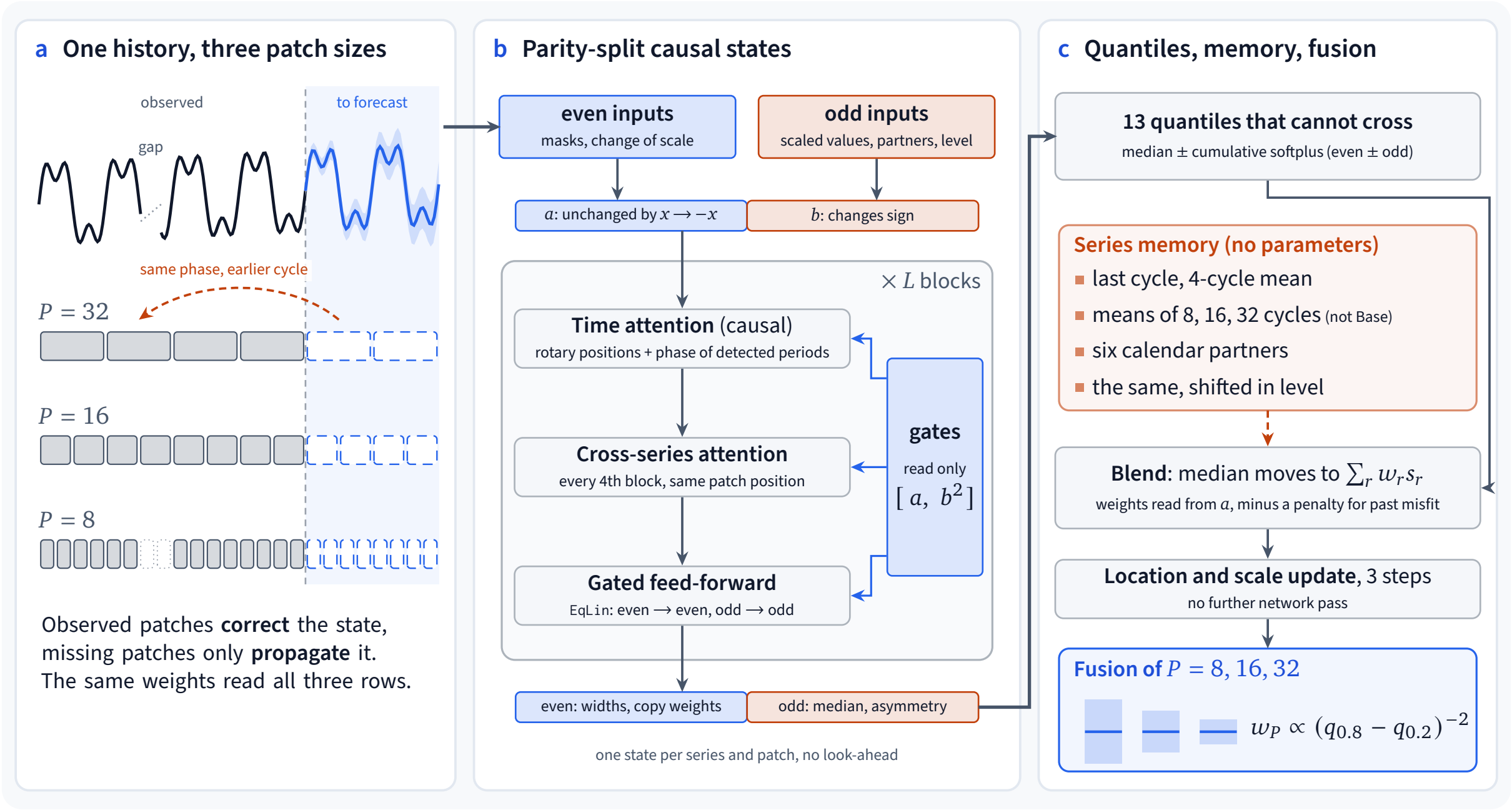
\begin{figure}[t]
\centering
\begin{tikzpicture}[x=0.98cm,y=1cm,
  >={Stealth[length=4.2pt,width=3.6pt]},
  every node/.style={font=\sfs,text=ink,inner sep=2pt},
  ttl/.style={font=\sffamily\bfseries\footnotesize,text=ink,anchor=west,inner sep=0pt},
  sub/.style={font=\sft,text=slate,inner sep=1pt},
  card/.style={draw=mist,line width=0.7pt,rounded corners=4pt,fill=white},
  mod/.style={draw=slate!45,line width=0.5pt,rounded corners=2.5pt,fill=mist!35,minimum height=0.62cm,align=center},
  evb/.style={draw=mid,line width=0.5pt,fill=mid!16,rounded corners=1.5pt},
  odb/.style={draw=brick,line width=0.5pt,fill=brick!14,rounded corners=1.5pt},
  flow/.style={->,line width=0.7pt,slate},
  mem/.style={->,line width=0.7pt,brick,dashed,dash pattern=on 2.2pt off 1.4pt},
]
\fill[mist!28,rounded corners=6pt] (-0.15,-0.2) rectangle (16.15,8.35);
\draw[card] (0,0) rectangle (4.75,8.15);
\draw[card] (4.95,0) rectangle (10.85,8.15);
\draw[card] (11.05,0) rectangle (16.0,8.15);
\node[ttl] at (0.2,7.83) {\textcolor{deep}{a}\;\;One history, three patch sizes};
\node[ttl] at (5.15,7.83) {\textcolor{deep}{b}\;\;Parity-split causal states};
\node[ttl] at (11.25,7.83) {\textcolor{deep}{c}\;\;Quantiles, memory, fusion};

\begin{scope}[shift={(0.25,0)}]
  \fill[mid!6] (2.88,2.18) rectangle (4.32,7.45);
  \draw[slate!55,line width=0.5pt,dash pattern=on 2pt off 1.5pt] (2.88,2.18) -- (2.88,7.45);
  \node[sub,anchor=south] at (1.44,7.18) {observed};
  \node[sub,anchor=south,text=mid] at (3.6,7.18) {to forecast};
  \draw[ink,line width=0.9pt] plot[domain=0:1.1,samples=60] (\x,{6.2+0.42*sin(\x*500)+0.18*sin(\x*1500)+0.05*\x});
  \draw[ink,line width=0.9pt] plot[domain=1.32:2.88,samples=80] (\x,{6.2+0.42*sin(\x*500)+0.18*sin(\x*1500)+0.05*\x});
  \draw[slate!60,line width=0.5pt,densely dotted] (1.1,6.02) -- (1.32,6.2);
  \node[sub] at (1.21,6.78) {gap};
  \fill[mid!22] plot[domain=2.88:4.32,samples=50] (\x,{6.2+0.42*sin(\x*500)+0.18*sin(\x*1500)+0.05*\x+0.07+0.12*(\x-2.88)}) -- plot[domain=4.32:2.88,samples=50] (\x,{6.2+0.42*sin(\x*500)+0.18*sin(\x*1500)+0.05*\x-0.07-0.12*(\x-2.88)}) -- cycle;
  \draw[mid,line width=0.9pt] plot[domain=2.88:4.32,samples=60] (\x,{6.2+0.42*sin(\x*500)+0.18*sin(\x*1500)+0.05*\x});
  \foreach \yy/\n/\w/\lab in {4.55/5/0.72/32,3.45/11/0.36/16,2.35/23/0.18/8}{
    \node[sub,anchor=west,font=\sfs] at (-0.05,\yy+0.52) {$P=\lab$};
    \foreach \i in {0,...,\n}{
      \pgfmathsetmacro{\a}{\i*\w}
      \pgfmathtruncatemacro{\obs}{\a+0.01<2.88 ? 1 : 0}
      \pgfmathtruncatemacro{\gap}{(\a>1.07 && \a+\w<1.46 && \w<0.3) ? 1 : 0}
      \ifnum\gap=1
        \draw[slate!55,line width=0.35pt,densely dotted,rounded corners=1pt] (\a+0.02,\yy) rectangle (\a+\w-0.02,\yy+0.3);
      \else\ifnum\obs=1
        \draw[slate,line width=0.4pt,fill=slate!22,rounded corners=1pt] (\a+0.02,\yy) rectangle (\a+\w-0.02,\yy+0.3);
      \else
        \draw[mid,line width=0.45pt,densely dashed,fill=white,rounded corners=1pt] (\a+0.02,\yy) rectangle (\a+\w-0.02,\yy+0.3);
      \fi\fi}}
  \draw[mem] (3.24,4.98) .. controls (2.7,5.42) and (1.7,5.42) .. (1.08,4.98);
  \node[sub,text=brick,fill=white,fill opacity=0.85,text opacity=1] at (2.0,5.5) {same phase, earlier cycle};
  \node[align=left,anchor=north west,font=\sfs,text width=4.2cm] at (-0.05,1.92) {Observed patches \textbf{correct} the state,\\ missing patches only \textbf{propagate} it.\\ The same weights read all three rows.};
\end{scope}

\begin{scope}[shift={(4.95,0)}]
  \node[evb,minimum width=2.5cm,minimum height=0.66cm,align=center] (ie) at (1.55,7.02) {\textbf{even inputs}\\[-1pt]{\sft masks, change of scale}};
  \node[odb,minimum width=2.5cm,minimum height=0.66cm,align=center] (io) at (4.35,7.02) {\textbf{odd inputs}\\[-1pt]{\sft scaled values, partners, level}};
  \draw[evb] (0.45,5.92) rectangle (2.95,6.24); \draw[odb] (2.95,5.92) rectangle (5.45,6.24);
  \node[font=\sft] at (1.7,6.08) {$a$: unchanged by $x\!\to\!-x$};
  \node[font=\sft] at (4.2,6.08) {$b$: changes sign};
  \draw[flow] (ie.south) -- (1.55,6.24); \draw[flow] (io.south) -- (4.35,6.24);
  \draw[slate!45,line width=0.6pt,rounded corners=4pt,fill=mist!22] (0.3,1.38) rectangle (5.6,5.6);
  \node[sub,anchor=east,font=\sfs] at (5.52,5.4) {$\times\,L$ blocks};
  \node[mod,minimum width=3.55cm] (ta) at (2.25,4.78) {\textbf{Time attention} (causal)\\[-1pt]{\sft rotary positions + phase of detected periods}};
  \node[mod,minimum width=3.55cm] (va) at (2.25,3.42) {\textbf{Cross-series attention}\\[-1pt]{\sft every 4th block, same patch position}};
  \node[mod,minimum width=3.55cm] (ff) at (2.25,2.06) {\textbf{Gated feed-forward}\\[-1pt]{\sft \texttt{EqLin}: even $\to$ even, odd $\to$ odd}};
  \draw[flow] (2.25,5.92) -- (ta.north);
  \draw[flow] (ta.south) -- (va.north); \draw[flow] (va.south) -- (ff.north);
  \node[evb,minimum width=0.98cm,minimum height=2.3cm,align=center] (gv) at (4.98,3.42) {\textbf{gates}\\[2pt]{\sft read only}\\[1pt]$[\,a,\;b^{2}]$};
  \draw[->,mid,line width=0.6pt] (gv.west |- ta) ++(0,-0.42) -| ($(ta.east)+(0.22,0)$) -- (ta.east);
  \draw[->,mid,line width=0.6pt] (gv.west) -- (va.east);
  \draw[->,mid,line width=0.6pt] (gv.west |- ff) ++(0,0.42) -| ($(ff.east)+(0.22,0)$) -- (ff.east);
  \node[sub,text=slate] at (2.25,4.1) {\,};
  \draw[evb] (0.45,0.72) rectangle (2.95,1.04); \draw[odb] (2.95,0.72) rectangle (5.45,1.04);
  \node[font=\sft] at (1.7,0.88) {even: widths, copy weights};
  \node[font=\sft] at (4.2,0.88) {odd: median, asymmetry};
  \draw[flow] (ff.south) -- (2.25,1.04);
  \node[sub] at (2.95,0.36) {one state per series and patch, no look-ahead};
\end{scope}

\begin{scope}[shift={(11.05,0)}]
  \node[mod,minimum width=4.5cm,minimum height=0.92cm] (qh) at (2.475,6.92) {\textbf{13 quantiles that cannot cross}\\[0pt]{\sft median $\pm$ cumulative \textsf{softplus}\,(even $\pm$ odd)}};
  \draw[brick!60,line width=0.6pt,rounded corners=3pt,fill=brick!5] (0.22,4.02) rectangle (4.73,5.98);
  \node[anchor=west,font=\sffamily\bfseries\scriptsize,text=brick] at (0.3,5.76) {Series memory (no parameters)};
  \foreach \yy/\t/\s in {5.4/{last cycle, 4-cycle mean}/x,5.02/{means of 8, 16, 32 cycles\,{\sft (not Base)}}/x,4.64/{six calendar partners}/x,4.26/{the same, shifted in level}/x}{
    \fill[brick!65] (0.4,\yy-0.045) rectangle (0.49,\yy+0.045);
    \node[anchor=west] at (0.5,\yy) {\t}; }
  \node[mod,minimum width=4.5cm,minimum height=0.86cm] (bl) at (2.475,3.2) {\textbf{Blend}: median moves to $\sum_r w_r s_r$\\[0pt]{\sft weights read from $a$, minus a penalty for past misfit}};
  \draw[flow] (qh.south) -- ++(0,-0.18) -| (4.87,3.9) |- (bl.east);
  \draw[mem] (2.475,4.02) -- (bl.north);
  \node[mod,minimum width=4.5cm,minimum height=0.62cm] (rf) at (2.475,2.13) {\textbf{Location and scale update}, 3 steps\\[-1pt]{\sft no further network pass}};
  \draw[flow] (bl.south) -- (rf.north);
  \draw[mid,line width=0.6pt,rounded corners=3pt,fill=mid!6] (0.22,0.2) rectangle (4.73,1.5);
  \node[anchor=west,font=\sffamily\bfseries\scriptsize,text=deep] at (0.3,1.28) {Fusion of $P=8,16,32$};
  \foreach \i/\h in {0/0.34,1/0.22,2/0.13}{
    \fill[mid!25] (0.5+0.62*\i,0.62-\h) rectangle (0.9+0.62*\i,0.62+\h);
    \draw[mid,line width=0.8pt] (0.5+0.62*\i,0.62) -- (0.9+0.62*\i,0.62);}
  \node[anchor=west,font=\fontsize{7}{8}\selectfont] at (2.22,0.68) {$w_P\propto(q_{0.8}-q_{0.2})^{-2}$};
  \draw[flow] (rf.south) -- (2.475,1.5);
\end{scope}
\draw[flow,line width=1pt] (4.62,7.02) -- (5.24,7.02);
\draw[flow,line width=1pt] (10.4,0.88) -- (10.95,0.88) |- (11.25,6.92);
\end{tikzpicture}
\caption{\textbf{TydFlow 1.0 in one picture.} (a) One network reads the history at three patch sizes; the forecast horizon is a run of missing patches. (b) Hidden states consist of an even half $a$ and an odd half $b$; all gates read only $[a,b^2]$, so parity survives every layer. (c) The output layer emits ordered quantiles, lets the median move to values copied from the series' own past, updates location and scale, and fuses the three readings by their band width.}
\label{fig:arch}
\end{figure}

\subsection{Forecasting as missing patches}
\label{sec:state}

Let $x\in\R^{V\times T}$ be a group of $V$ series that end at the same time, with a mask $m$ of observed values. A token is one series over one patch of $P$ steps. For every token $i$ we keep the running mean $\mu_i$ and standard deviation $\sigma_i$ of the values observed up to and including patch $i$, and work with
\begin{equation}
z = \operatorname{asinh}\!\big((x-\mu_i)/\sigma_i\big),
\end{equation}
which is linear for ordinary values and logarithmic for outliers. Token $i$ predicts patch $i+1$ in its own units $(\mu_i,\sigma_i)$.

The network is causal. An observed patch adds information to the state; a missing patch contributes only its mask, so the state is propagated. Forecasting needs no special decoder: a horizon of $H$ steps is $\lceil H/P\rceil$ missing patches at the end of the series, processed in one pass. Gaps inside the history are handled by the same rule, without imputation. Because location and scale of missing patches are still unknown, they are first held at their last observed values and then updated with the model's own medians. Three such fixed-point steps suffice and need no further network pass.

A token reads its own patch, the previous patch, the calendar partners of \cref{sec:mem}, and for covariates with known future (used in pretraining; not yet exposed in the v1.0 release interface, \cref{sec:limits}) the next patch. It also reads four scalars: the position of zero, the change of level, the change of scale and the share of observed points. Patches of 8 and 16 steps are stretched to the 32 inputs of the shared projection and marked by a learned embedding of the patch size. The same weights therefore serve all three resolutions.

\subsection{A backbone that respects sign}
\label{sec:parity}

We split every hidden vector into an even half $a$, which stays the same when the series is mirrored, and an odd half $b$, which changes sign. Scaled values, level changes and copied values enter the odd half. Masks, scale changes, patch size and role enter the even half. Three building blocks keep the halves apart:
\begin{equation}
\begin{gathered}
\texttt{EqLin}(a,b) = \big(W_\ev a,\; W_\od b\big),\qquad
\texttt{view}(a,b) = [\,a,\;b\odot b\,],\\
\texttt{EqMLP}(h) = \texttt{EqLin}\big(\operatorname{SiLU}(G\,\texttt{view}(h))\odot\texttt{EqLin}(h)\big).
\end{gathered}
\label{eq:blocks}
\end{equation}
\texttt{EqLin} has no bias. Every quantity that must not change under a mirror, such as gates and copy weights, is a function of $\texttt{view}(h)$. The input projection and the output head use the same principle with separate even and odd inputs.

\paragraph{Time attention} Queries, keys and values come from \texttt{EqLin}, so the logit
\begin{equation}
q^{\top}k = q_\ev^{\top}k_\ev + q_\od^{\top}k_\od
\end{equation}
is a sum of an even-even and an odd-odd product and does not change under a mirror. Queries and keys are normalised \citep{qknorm,rmsnorm}, and the result is multiplied by a sigmoid gate read from $\texttt{view}(h)$. Positions enter as rotations \citep{rope} inside each half. The four slowest rotary frequencies are replaced by the phase $2\pi\,(iP/\tau_k \bmod 1)$ of up to four periods $\tau_k$ that a spectral test detects in the series. Two heads per layer have no positions at all and can match content at any distance.

\paragraph{Cross-series attention} Every fourth block also attends across the series of a group at the same patch position. The mask is $\neg(\mathrm{exo}\wedge\neg\mathrm{exo}^{\top})$: a covariate never reads a target, a target reads everything. Groups of different size are packed into one table, so univariate and multivariate series share all weights.

\subsection{Quantiles that cannot cross}
\label{sec:quantiles}

For each step the head emits an odd median $c$, six odd numbers $\beta_k$ and six even numbers $\alpha_k$. The 13 quantiles at levels 0.01, 0.05, 0.1, \dots, 0.9, 0.95, 0.99 are
\begin{equation}
\hat z_{0.5}=c,\qquad
\hat z_{0.5+\delta_k} = c+\sum_{j\le k}\operatorname{softplus}(\alpha_j+\beta_j),\qquad
\hat z_{0.5-\delta_k} = c-\sum_{j\le k}\operatorname{softplus}(\alpha_j-\beta_j).
\label{eq:head}
\end{equation}
Every increment is positive, so the order of the quantiles is part of the parametrisation \citep{he1997}. A mirror turns $\beta_j$ into $-\beta_j$ and exchanges the two sums.

\begin{proposition}[Exact reflection equivariance and strict quantile monotonicity]
\label{prop:main}
Let $Q_\tau(x)$ be the $\tau$-quantile that the TydFlow network emits after the memory of \cref{sec:mem}, the location--scale update and the fusion of \cref{sec:fusion}. For every parameter vector, every mask and every series $x$, in exact arithmetic:
(i)~$Q_\tau(-x) = -\,Q_{1-\tau}(x)$ for all levels $\tau$ of the head;
(ii)~$Q_\tau(x) < Q_{\tau'}(x)$ whenever $\tau<\tau'$ and the scaled values lie inside the numerical clamp $|\hat z|<15$.
\end{proposition}

\textit{Idea of the proof.} Statistics, period detection and calendar lookup are odd or even in $x$. Each block maps (even, odd) to (even, odd) because it is built from \cref{eq:blocks} and from logits that are even. The head converts parity into exchanged quantiles. All later steps are weighted averages with even, positive weights, or strictly increasing maps. \Cref{app:proof} goes through every layer.

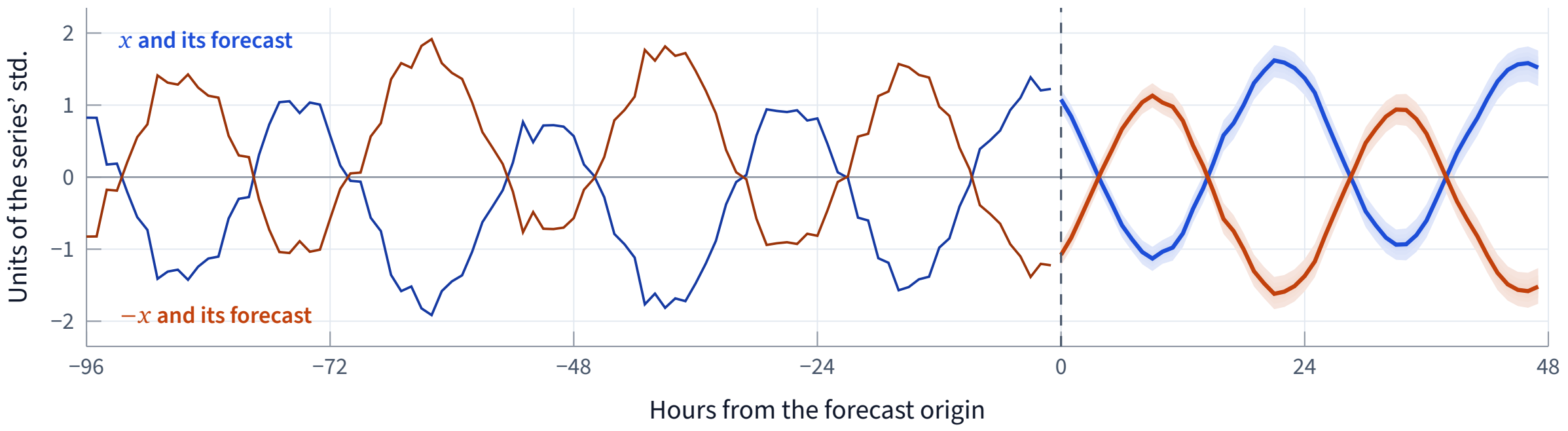
\begin{figure}[t]
\centering
\begin{tikzpicture}
\begin{axis}[rep,width=16.35cm,height=5.0cm,xmin=-96,xmax=48,ymin=-2.35,ymax=2.35,xlabel={Hours from the forecast origin},ylabel={Units of the series' std.},xtick={-96,-72,-48,-24,0,24,48},ytick={-2,-1,0,1,2},grid=major,axis x line*=bottom,axis y line*=left]
\addplot[slate!60,line width=0.5pt,forget plot] coordinates {(-96,0) (48,0)};
\foreach \p/\c in {q/deep,m/brick}{
  \foreach \lo/\hi/\o in {1/9/14,2/8/16,3/7/18,4/6/20}{
    \edef\tmp{\noexpand\addplot[draw=none,name path=A,forget plot,unbounded coords=discard] table[x=t,y=\p\lo,col sep=comma]{figures/data/mirror.csv};
      \noexpand\addplot[draw=none,name path=B,forget plot,unbounded coords=discard] table[x=t,y=\p\hi,col sep=comma]{figures/data/mirror.csv};
      \noexpand\addplot[\c!\o,forget plot] fill between[of=A and B];}\tmp}}
\addplot[deep!75!black,line width=0.7pt,unbounded coords=discard] table[x=t,y=x,col sep=comma]{figures/data/mirror.csv};
\addplot[brick!80!black,line width=0.7pt,unbounded coords=discard] table[x=t,y=xm,col sep=comma]{figures/data/mirror.csv};
\addplot[deep,line width=1.2pt,unbounded coords=discard] table[x=t,y=q5,col sep=comma]{figures/data/mirror.csv};
\addplot[brick,line width=1.2pt,unbounded coords=discard] table[x=t,y=m5,col sep=comma]{figures/data/mirror.csv};
\addplot[slate,dashed,line width=0.6pt] coordinates {(0,-2.35) (0,2.35)};
\node[font=\sffamily\bfseries\scriptsize,text=deep,anchor=south west] at (axis cs:-94,1.62) {$x$ and its forecast};
\node[font=\sffamily\bfseries\scriptsize,text=brick,anchor=north west] at (axis cs:-94,-1.62) {$-x$ and its forecast};
\end{axis}
\end{tikzpicture}
\caption{\textbf{A mirrored series gets exactly the mirrored forecast.} TydFlow-1.0-Tiny forecasts an hourly series and, in a separate call, its negative (median and four central bands). Over \nEqSeries\ series and \nEqChecks\ inference settings on a CPU, the largest deviation between $Q_\tau(-x)$ and $-Q_{1-\tau}(x)$ is $\nEqError$. If the quantiles are not exchanged, the median deviation is at least \nEqControl\ standard deviations, so the check is not empty.}
\label{fig:mirror}
\end{figure}

\Cref{fig:mirror} shows the property for the released weights. Floating-point rounding is symmetric in sign, which is why the identity survives in 32-bit arithmetic without any error. The smallest gap between neighbouring quantiles over \nEqDecoded\ decoded steps is $\nEqGap$ in scaled units. One rule outside the network breaks the symmetry on purpose: series that were never negative receive no negative forecast.

\subsection{Series memory: copy, do not memorise}
\label{sec:mem}

The memory offers the output layer raw values that were observed at a meaningful distance from the step to be forecast. It has no parameters and never looks ahead.

\paragraph{Cycles} Among the detected periods, the one whose previous cycle has predicted the series' own past best is selected. If over the last cycle a neighbouring lag has less than half the error, that lag is used instead, so a slowly drifting phase is followed. The memory then offers the last cycle, the mean of the last four, and in Tiny, Mini and Small the means of the last 8, 16 and 32 cycles.

\paragraph{Calendar} The sampling step alone determines six partners: one day, one week, 51, 52 and 53 weeks, and 104 weeks earlier. They are read from the full history, also from before the attention window. If a partner is itself in the future, whole cycles are added until it is known. Each partner is offered twice: as it is, and shifted by the mean difference between series and partner over the last \nCalPatches\ patches.

\paragraph{Rated blending} Source $r$ with scaled value $s_r$ comes with a misfit $\rho_r$, the error it would have made on the points observed so far. The median becomes a convex combination
\begin{equation}
\tilde c = w_0\,c+\sum_r w_r s_r,\qquad
(w_0,w_1,\dots)=\operatorname{softmax}\big(0,\;g_1-\operatorname{softplus}(\gamma_1)\,\rho_1,\;\dots\big),
\label{eq:blend}
\end{equation}
where $g_r$ is read from the even half of the state and $\gamma_r$ is a learned penalty. Sources that do not exist get weight zero. All quantiles move with the median, so width and order stay as they are. Retrieval models search a database of other series \citep{raf,raft,timeraf}; here the database is the series itself and the key is time.

\subsection{Fusion by uncertainty and general rules}
\label{sec:fusion}

Each patch size with at least eight patches of history (always including $P=8$) gives its own quantiles, from up to \nCapFine\ steps of history for $P=8$ and $16$, and up to \nCapCoarse\ for $P=32$. They are averaged per series with weights
\begin{equation}
w_P \;\propto\; \big(\overline{q_{0.8}-q_{0.2}}\big)_P^{-2},
\label{eq:fusion}
\end{equation}
where the bar is the mean over the horizon. A resolution that is unsure of a series counts less. This is one network evaluated at three resolutions, not an ensemble of networks.

A few rules act on the values and the sampling step. They are the same for all data sets, and no data set name is used.
\begin{itemize}
\item \textit{Trend} (daily and coarser): a trending series gets the mean of the direct forecast and the accumulated forecast of its first differences, following the rule published with Chronos-3 \citep{chronos3}.
\item \textit{Blocks} (finer than hourly): the forecast's block means are shifted towards the forecasts of the series averaged over 2, 4, 8 and 16 steps.
\item \textit{Range}: series that were never negative stay non-negative, and integer series get integer forecasts.
\item \textit{Groups}: series that share the forecast origin are read together, at most 128 at a time.
\end{itemize}

\section{Pretraining}
\label{sec:training}

\subsection{Data}
\label{sec:data}

TydFlow is pretrained on \nDataPoints\ billion observations from \nDataSources\ public sources (\cref{tab:data}). They cover weather and climate, energy, buildings, traffic, transit, air quality, physiology, retail, web traffic and the monitoring of machines and clouds, sampled from sub-second to yearly. We use no series from a random generator, such as sums of sinusoids or samples from a Gaussian process, and no labels of a teacher model. A few public sources are themselves the output of physical models, among them climate reanalysis and simulated solar plants, and we count them as what they are.

\Needspace*{4\baselineskip}
Four choices make this data go further.
\begin{itemize}
\item \textit{Mixing within a source.} For small sources (below \nSmixLimit\ million observations), \nSmixShare\% of the rows are convex combinations of two stretches of the same source. Sampling rate and character stay real while the number of distinct rows grows. It lowered the validation error by \nSmixGain\%.
\item \textit{Repeated real segments.} In \nRepShare\% of the univariate rows, a segment of the row itself is repeated with a slowly drifting level and gain and some noise. The network learns when a copy can be trusted.
\item \textit{Aggregation.} In \nAggShare\% of the draws the series is first averaged over 2 to 30 steps, which adds coarser sampling rates.
\item \textit{Hidden runs.} In \nSpanShare\% of the rows a further run of up to 512 steps is hidden, so that forecasting and imputation are the same task at every position of the window.
\end{itemize}
\Cref{sec:ablation} shows what generated data, distillation and longer training achieved instead.

\begin{table}[t]
\centering\footnotesize
\caption{\textbf{Pretraining data by group.} Points are observed values in billions. The last column gives the terms as stated by the providers; \cref{app:data} has the details.}
\label{tab:data}
\begin{tabularx}{\textwidth}{@{}>{\raggedright\arraybackslash}p{3.5cm}>{\raggedright\arraybackslash}Xrr>{\raggedright\arraybackslash}p{3.4cm}@{}}
\toprule
Group & Content & Sources & Points & Terms\\
\midrule
GIFT-Eval training split \citep{gifteval} & Benchmark series up to the start of the validation region & 54 & 0.15 & Apache-2.0 (collection)\\\addlinespace[2.5pt]
GIFT-Eval pre-training collection \citep{gifteval} & Energy, buildings, transport, weather reanalysis and climate models \citep{era5,cmip6}, cloud traces, web traffic, retail & 76 & 20.66 & Apache-2.0 (collection)\\\addlinespace[2.5pt]
Simons-Pretrain (39 of its sets) \citep{simons} & Hydrology, sensors, physiology, web traffic, mobility, satellite & 39 & 7.63 & per set, see its notice file\\\addlinespace[2.5pt]
BOOM and Quito \citep{toto} & Observability metrics; application traffic & 8 & 1.68 & Apache-2.0; CC BY 4.0\\\addlinespace[2.5pt]
US weather, ocean and river stations & NOAA ISD, GHCN-Daily, NDBC buoys, CO-OPS tides, SURFRAD; USGS stream gauges & 10 & 0.76 & US Government data\\\addlinespace[2.5pt]
Air quality & US EPA hourly monitors; European Environment Agency 2019--2025 & 2 & 0.56 & public data of the agencies\\\addlinespace[2.5pt]
Electricity demand & EIA, NYISO, NESO, UK Power Networks, \'Eco2mix (France) & 9 & 0.17 & UKPN CC BY 4.0; \'Eco2mix Licence Ouverte; others provider terms\\\addlinespace[2.5pt]
Simulated solar plants & NREL 2006 solar integration data, without the plants of the benchmark's state, January--August only & 3 & 0.56 & US Government data\\\addlinespace[2.5pt]
Road, taxi and air traffic & Paris road sensors, Victoria traffic signals, WebTRIS (England), New York TLC, US on-time flights & 8 & 1.03 & Paris ODbL; Victoria CC BY 4.0; others provider terms\\\addlinespace[2.5pt]
Transit and bike sharing & MTA, Chicago rail, Citi Bike, Divvy, Capital Bikeshare, Bluebikes, Ecobici & 8 & 0.19 & provider terms\\\addlinespace[2.5pt]
Machine and cloud monitoring & IBM Cloud Console \citep{ibmcloud}, SURF Lisa cluster \citep{surflisa}, Server Machine Dataset \citep{smd}, TimeTrack \citep{timetrack} & 9 & 2.25 & CC BY 4.0; SMD MIT\\\addlinespace[2.5pt]
Population, health and web counts & Daily births, Our World in Data, Eurostat weekly, Wikimedia page views & 4 & 0.01 & provider terms\\\addlinespace[2.5pt]
 
\bottomrule
\end{tabularx}
\end{table}

\subsection{Objective and optimisation}
\label{sec:recipe}

Every token predicts the next patch, so one window yields a training signal at all positions, for all three patch sizes and at all distances from the last observation. The loss is the pinball loss averaged over the 13 quantiles, computed in scaled units,
\begin{equation}
\mathcal L=\frac{\sum_{i} \omega_i\, \frac{1}{13}\sum_{\tau} 2\,\big|\,(\mathbf 1[z_i<\hat z_{i,\tau}]-\tau)\,(z_i-\hat z_{i,\tau})\big|}{\sum_i\omega_i},
\qquad \omega_i\propto \sqrt{n_i+\nLossOffset}\;\; u_i^{-1/4}\,,
\label{eq:loss}
\end{equation}
where $n_i$ is the number of steps the token has already seen and $u_i$ is the width of its own 80\% band, taken without gradient. The first factor favours tokens with enough history, the second keeps volatile series from dominating. The location--scale update of \cref{sec:state} is part of the loss, so the network is trained in the units in which it is used.

We train with Muon \citep{muon} on the weight matrices of the blocks, except the gates, and AdamW \citep{adamw} on everything else. After \nWarmSteps\ warm-up steps the learning rate stays constant and then falls linearly over the last \nStepsDecay\ steps. An exponential moving average of the weights is released. Each step reads \nBatchTokens\ patch tokens from windows of \nWinMin\ to \nWinMax\ steps. Tiny, Mini and Small share one recipe and differ only in width, depth and a learning rate of $\nLrWidth/D$. They read \nTokensSmall\ billion tokens in \nStepsSmall\ steps each. Base was trained in three consecutive stages with a source pool that grew from stage to stage, \nStepsBase\ steps in total, with optimiser state and averages carried over (\cref{tab:recipe}).

\subsection{Leakage prevention and protocol}
\label{sec:leakage}

GIFT-Eval distinguishes \emph{pretrained} from \emph{zero-shot} models. TydFlow is a \emph{pretrained} entry: the training split of the benchmark is part of our pretraining data, with \nGiftShare\% of the draws for Tiny, Mini and Small and \nBaseGiftLow\%--\nBaseGiftHigh\% in the three stages of Base (\cref{tab:recipe}). In windows of 256 steps or fewer, which are \nShortShare\% of the batches, its share is \nGiftShort\%. The validation region and the test windows are not used for training. A zero-shot model such as TimesFM-3, Timestral or TimeH2O does not use the training split, which is the stricter setting, and we mark the type of every model in our tables. There is no fine-tuning step for the benchmark, and one set of weights serves all configurations.

Public archives often contain benchmark series under another name. We therefore scanned the sources we collected ourselves, the observability sets and Simons-Pretrain for the shape of the test windows: 16 consecutive values, standardised, rounded and hashed, compared at two offsets, with smooth windows left out because they match by chance. The scan and the checks around it had consequences:
\begin{itemize}
\item \nLeakRemoved\ energy and economic statistics sources were removed. One of them covered \nLeakYearly\% of the test windows of M4 yearly.
\item \nLeakPlants\ solar plants in the state covered by the benchmark were removed, and the remaining plants are used for months outside the test period only.
\item \nExcludedNames\ data sets with a known overlap in content, among them M5, Favorita and Tourism, were excluded by name.
\end{itemize}

\paragraph{Model selection} Architecture, data and recipe were developed on validation windows cut from the end of the training split, and every experiment in \cref{sec:ablation} is reported on them. For Base, two final candidates were statistically indistinguishable on validation (difference $\nAltValid\pm\nAltValidSe$\%); both achieve fourth place on GIFT-Eval (\nBaseMASE\ MASE / \nBaseCRPS\ CRPS for the released checkpoint versus \nAltMASE\ / \nAltCRPS\ for the alternative), showing that the leaderboard placement is insensitive to this tie.

\section{Evaluation}
\label{sec:eval}

\subsection{Setup}
GIFT-Eval \citep{gifteval} contains \nNConfig\ configurations of \nNData\ data sets and sampling rates from ten seconds to one year, 1 to \nMaxVariates\ variates and short, medium and long horizons. We report the mean absolute scaled error (MASE) of the median and the continuous ranked probability score (CRPS) over nine deciles \citep{gneiting}, both as geometric means of the ratio to Seasonal Naive, and the mean rank that orders the leaderboard. Relative changes of error between models (\cref{tab:paired} and \cref{fig:heat,fig:knockout,fig:ablation,fig:anatomy}) are given in symmetric log-percentage points, $100\,\Delta\ln(\cdot)$, which add up under geometric means and agree with ordinary per cent for small changes. All ranks come from the leaderboard's own code, applied to its snapshot of 28 December 2026 with our result files added. The snapshot holds \nBoardModels\ entries. The default view shows the \nBoardYes\ of them with public replication code, to which we add our four. TydFlow uses the same inference settings for every configuration. Series with the same forecast origin are read together, as they would be in use.

\subsection{Leaderboard}

\begin{table}[t]
\centering\small
\caption{\textbf{GIFT-Eval leaderboard, default view, 28 December 2026.} All \nNConfig\ configurations. MASE and CRPS are relative to Seasonal Naive. As on the leaderboard, mean ranks are taken over all \nBoardAll\ entries of the board, and the \nBoardYesAll\ entries of this view are ordered by the mean MASE rank. Agentic systems combine several models. A dash marks a size that is not published.}
\label{tab:leaderboard}
\begin{tabular}{@{}rllrrrrr@{}}
\toprule
 & & & & \multicolumn{2}{c}{Point forecast} & \multicolumn{2}{c}{Distribution}\\
\cmidrule(lr){5-6}\cmidrule(l){7-8}
Place & Model & Type & Params (M) & MASE & Mean rank & CRPS & Mean rank\\
\midrule
1 & Chronos-3 Large & pretrained & 1,507.5 & 0.6372 & 38.7 & 0.4299 & 36.1\\
2 & Chronos-3 Base & pretrained & 473.4 & 0.6445 & 41.6 & 0.4354 & 39.1\\
3 & Chronos-3 Small & pretrained & 155.6 & 0.6514 & 44.6 & 0.4409 & 44.1\\
\rowcolor{ourrow} \textbf{4} & \textbf{TydFlow-1.0-Base} & \textbf{pretrained} & \textbf{315.7} & \textbf{0.6489} & \textbf{47.8} & \textbf{0.4415} & \textbf{47.6}\\
5 & Timestral-209M & zero-shot & 209.3 & 0.6575 & 53.7 & 0.4460 & 49.5\\
6 & TW3Cast & agentic & -- & 0.6511 & 54.2 & 0.4507 & 63.2\\
\rowcolor{ourrow} \textbf{7} & \textbf{TydFlow-1.0-Small} & \textbf{pretrained} & \textbf{135.1} & \textbf{0.6565} & \textbf{54.7} & \textbf{0.4472} & \textbf{54.3}\\
8 & OpenTSLM-TeeMoE & agentic & -- & 0.6560 & 54.7 & 0.4489 & 59.4\\
9 & Zitra-Titan-3.5 & pretrained & -- & 0.6530 & 55.1 & 0.4427 & 50.6\\
10 & TimeH2O-v1 & zero-shot & 108.8 & 0.6536 & 55.5 & 0.4405 & 52.5\\
\rowcolor{ourrow} \textbf{11} & \textbf{TydFlow-1.0-Mini} & \textbf{pretrained} & \textbf{52.8} & \textbf{0.6597} & \textbf{56.7} & \textbf{0.4492} & \textbf{55.7}\\
12 & Chronos-3 Mini & pretrained & 46.4 & 0.6645 & 58.2 & 0.4501 & 52.5\\
13 & Timestral-123M & zero-shot & 122.6 & 0.6589 & 58.6 & 0.4476 & 54.2\\
14 & IK-QuadTSFM & agentic & -- & 0.6630 & 59.4 & 0.4544 & 62.2\\
15 & Zitra-Core-v3 & pretrained & 255.6 & 0.6551 & 62.6 & 0.4473 & 59.5\\
16 & Zitra-Core-3.5 & pretrained & 255.6 & 0.6574 & 64.1 & 0.4479 & 58.9\\
\rowcolor{ourrow} \textbf{17} & \textbf{TydFlow-1.0-Tiny} & \textbf{pretrained} & \textbf{18.9} & \textbf{0.6666} & \textbf{65.9} & \textbf{0.4526} & \textbf{60.1}\\
18 & RacineCast-1-NC & agentic & -- & 0.6719 & 67.9 & 0.4596 & 69.7\\
19 & RacineCast-1 & agentic & -- & 0.6716 & 68.2 & 0.4598 & 71.4\\
20 & Simons-297M & zero-shot & 297.2 & 0.6731 & 69.1 & 0.4574 & 68.1\\
21 & ChakraTS-OS-10M & zero-shot & 10.6 & 0.6737 & 70.0 & 0.4613 & 68.8\\
22 & TimesFM-3 & zero-shot & 330.7 & 0.6668 & 71.3 & 0.4557 & 68.8\\
\multicolumn{8}{c}{\color{slate}$\cdots$}\\[-1pt]
26 & Chronos-3 Tiny & pretrained & 24.7 & 0.6767 & 76.6 & 0.4606 & 72.0\\
27 & Timestral-28M & zero-shot & 27.8 & 0.6780 & 79.6 & 0.4610 & 72.9\\
28 & Toto-2.0-2.5B-FT & fine-tuned & -- & 0.6791 & 80.0 & 0.4634 & 81.2\\
 
\bottomrule
\end{tabular}
\end{table}

TydFlow-1.0-Base reaches a MASE of \nBaseMASE\ and takes fourth place behind Chronos-3 Large, Base and Small (\cref{tab:leaderboard}). Its MASE is the third lowest of the view, below that of Chronos-3 Small. The other sizes follow at places \nSmallPlace, \nMiniPlace\ and \nTinyPlace. Four observations stand out.

\paragraph{Small models gain most} Tiny lowers the error of Chronos-3 Tiny by \nTinyCThreeDiffAbs\% MASE with \nTinyVsCThreeTinyParams\% fewer parameters and is better on \nTinyCThreeWins\ of \nNConfig\ configurations. It ranks above TimesFM-3, a zero-shot model \nTinyVsTimesFMParams\ times its size, at practically the same MASE and a CRPS that is \nTinyVsTimesFMCRPSAbs\% lower. Mini is ahead of Chronos-3 Mini in MASE, CRPS and place, while Chronos-3 Mini keeps the better mean CRPS rank.

\paragraph{Error falls with every size} From one size to the next the MASE drops by \nMiniTinyDiffAbs\%, \nSmallMiniDiffAbs\% and \nBaseSmallDiffAbs\%, and the larger model wins on \nMiniTinyWins, \nSmallMiniWins\ and \nBaseSmallWins\ configurations. \nParetoSizes\ lie on the Pareto front of MASE against parameters among all models of the view with a published size.

\paragraph{Univariate series are the strongest field} On the \nBdUniN\ univariate configurations Base has the lowest MASE of all models in \cref{tab:breakdown}, \nBdUniBase\ against \nBdUniCThreeLarge\ for Chronos-3 Large with \nBaseVsCThreeLargeParams\ times the parameters. It also leads on 5-minute, 15-minute, daily and monthly data and ties with Chronos-3 Large on short horizons (\nBdShortBase). Two configurations matter here: on monthly US births and on M4 daily, the large Chronos-3 models are unusually weak. Without these two, Chronos-3 Large leads on univariate series with \nBdUniRestCThreeLarge\ to \nBdUniRestBase.

\paragraph{How certain are these differences} \Cref{tab:paired} gives the mean change per configuration with an interval from resampling data sets. The step from Tiny to Mini is clear, and the step from Small to Base just excludes zero. The interval for the lead of Tiny over Chronos-3 Tiny ends at zero. Between Small, Base and the Chronos-3 models of similar size, neither side has a clear lead.

\begin{table}[t]
\centering\small
\caption{\textbf{Paired comparisons on the \nNConfig\ test configurations.} Mean change of the first model against the second in log-percentage points (\cref{sec:eval}; negative is better), with a 95\% interval from a bootstrap over the \nNData\ data sets, and the number of configurations on which the first model is better.}
\label{tab:paired}
\begin{tabular}{@{}llrrrrrrr@{}}
\toprule
 & & & \multicolumn{3}{c}{MASE} & \multicolumn{3}{c}{CRPS}\\
\cmidrule(lr){4-6}\cmidrule(l){7-9}
TydFlow & Against & Size ratio & Change & 95\% interval & Better & Change & 95\% interval & Better\\
\midrule
Tiny & Chronos-3 Tiny & 0.76 & $-$1.5 & [$-$2.9, +0.0] & 63 & $-$1.7 & [$-$3.7, +0.2] & 62\\
Tiny & TimesFM-3 & 0.06 & $-$0.0 & [$-$1.9, +2.0] & 58 & $-$0.7 & [$-$2.8, +1.6] & 60\\
Mini & Chronos-3 Mini & 1.14 & $-$0.7 & [$-$2.4, +0.8] & 42 & $-$0.2 & [$-$2.8, +2.2] & 43\\
Small & Chronos-3 Small & 0.87 & +0.8 & [$-$1.5, +3.0] & 31 & +1.4 & [$-$1.1, +4.2] & 34\\
Small & Timestral-209M & 0.65 & $-$0.2 & [$-$2.1, +1.8] & 42 & +0.3 & [$-$1.8, +2.4] & 48\\
Base & Chronos-3 Small & 2.03 & $-$0.4 & [$-$3.0, +2.0] & 41 & +0.1 & [$-$2.8, +3.0] & 45\\
Base & Chronos-3 Base & 0.67 & +0.7 & [$-$2.4, +3.8] & 31 & +1.4 & [$-$2.4, +5.3] & 33\\
Base & Chronos-3 Large & 0.21 & +1.8 & [$-$1.1, +5.4] & 31 & +2.7 & [$-$1.0, +6.8] & 29\\
\addlinespace[3pt]
Mini & Tiny & 2.80 & $-$1.0 & [$-$1.7, $-$0.5] & 74 & $-$0.8 & [$-$1.6, +0.1] & 64\\
Small & Mini & 2.56 & $-$0.5 & [$-$1.1, +0.2] & 60 & $-$0.4 & [$-$1.3, +0.5] & 51\\
Base & Small & 2.34 & $-$1.2 & [$-$2.3, $-$0.0] & 69 & $-$1.3 & [$-$2.6, $-$0.1] & 65\\
 
\bottomrule
\end{tabular}
\end{table}

\subsection{Where the family is strong}

\begin{figure}[t]
\centering
\begin{tikzpicture}[x=0.605cm,y=0.62cm]
\newcommand{\heatcell}[5]{\fill[#3] (#1,-#2) rectangle ++(0.96,0.94); \node[font=\sffamily\fontsize{5.4}{6}\selectfont,text=#4,inner sep=0pt] at ($(#1,-#2)+(0.48,0.47)$) {#5};}
\newcommand{\heatcol}[3]{\node[font=\sfs,text=ink,rotate=52,anchor=west,inner sep=1pt] at ($(#1,1.0)+(0.42,0)$) {#2}; \node[font=\sft,text=slate,inner sep=0pt] at ($(#1,-3.32)+(0.48,0)$) {#3};}
\newcommand{\heathead}[2]{\node[font=\sffamily\bfseries\scriptsize,text=deep,inner sep=0pt] at (#1,3.62) {#2};}
\input{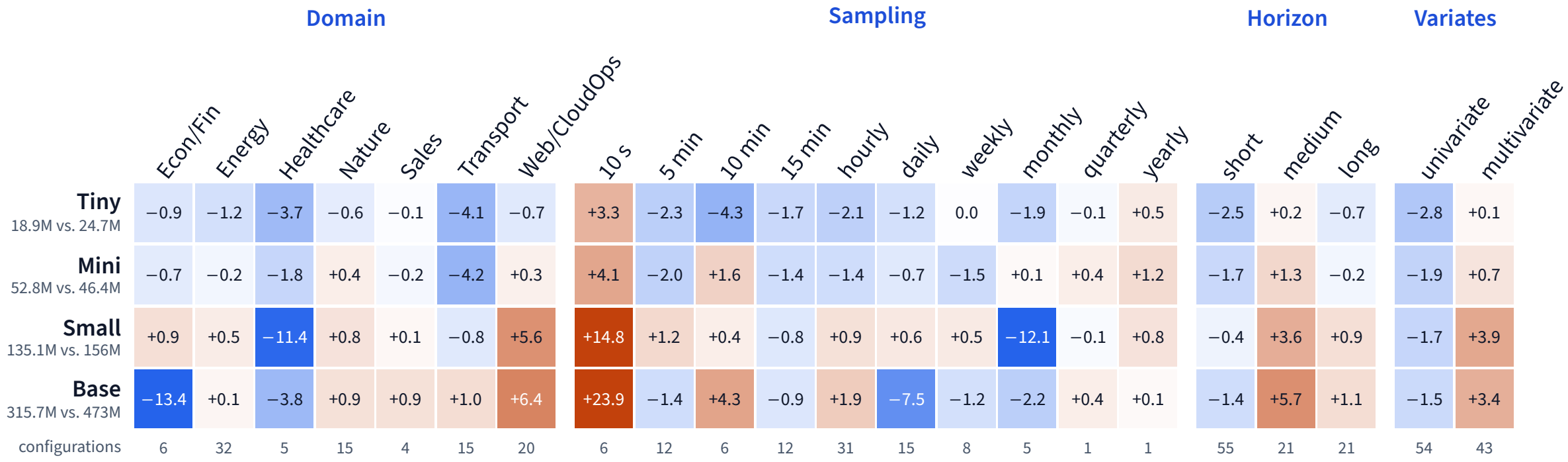}
\foreach \y/\a/\b in {0/Tiny/\nTinyParams M vs.\ \nCThreeTinyParams M,1/Mini/\nMiniParams M vs.\ \nCThreeMiniParams M,2/Small/\nSmallParams M vs.\ \nCThreeSmallParams M,3/Base/\nBaseParams M vs.\ \nCThreeBaseParams M}{
  \node[anchor=east,font=\sffamily\bfseries\scriptsize,align=right,inner sep=1pt] at (-0.15,-\y+0.63) {\a};
  \node[anchor=east,font=\sft,text=slate,inner sep=1pt] at (-0.15,-\y+0.26) {\b};}
\node[anchor=east,font=\sft,text=slate,inner sep=1pt] at (-0.15,-3.32) {configurations};
\end{tikzpicture}
\caption{\textbf{Tiny is ahead of its Chronos-3 counterpart in \nTinyHeatBetter\ of \nHeatGroups\ groups.} Change of MASE in log-percentage points (\cref{sec:eval}) between each TydFlow size and the Chronos-3 model of the same name, by domain, sampling rate, horizon and number of variates. Blue: TydFlow is better. Sizes differ, as shown on the left; TydFlow Base has two thirds of the parameters of Chronos-3 Base.}
\label{fig:heat}
\end{figure}

\begin{table}[t]
\centering\footnotesize
\setlength{\tabcolsep}{3.1pt}
\caption{\textbf{MASE by domain, sampling rate, horizon and number of variates}, relative to Seasonal Naive (geometric means). $n$ is the number of configurations. Bold marks the lowest value in a row.}
\label{tab:breakdown}
\begin{tabular}{@{}clr@{\hskip 9pt}rrrr@{\hskip 11pt}rrrrr@{\hskip 11pt}rr@{}}
\toprule
 & & & \multicolumn{4}{c@{\hskip 11pt}}{TydFlow 1.0} & \multicolumn{5}{c@{\hskip 11pt}}{Chronos-3} & Timestral & TimesFM\\
\cmidrule(l{-1pt}r{9pt}){4-7}\cmidrule(l{-1pt}r{9pt}){8-12}
 & Group & $n$ & Tiny & Mini & Small & Base & Tiny & Mini & Small & Base & Large & 209M & 3\\
\midrule
\multirow{7}{*}{\rotatebox[origin=c]{90}{\textsf{\scriptsize Domain}}} & Econ/Fin & 6 & 0.715 & 0.709 & 0.706 & \textbf{0.695} & 0.722 & 0.713 & 0.700 & 0.795 & 0.748 & 0.727 & 0.739\\
 & Energy & 32 & 0.781 & 0.775 & 0.769 & 0.764 & 0.790 & 0.776 & 0.766 & 0.763 & \textbf{0.758} & 0.772 & 0.798\\
 & Healthcare & 5 & 0.516 & 0.507 & 0.499 & \textbf{0.476} & 0.535 & 0.516 & 0.559 & 0.494 & 0.523 & 0.524 & 0.535\\
 & Nature & 15 & 0.691 & 0.686 & 0.681 & 0.679 & 0.695 & 0.684 & 0.675 & 0.673 & \textbf{0.664} & \textbf{0.664} & 0.687\\
 & Sales & 4 & 0.668 & 0.666 & 0.667 & 0.668 & 0.669 & 0.668 & 0.666 & \textbf{0.662} & 0.666 & 0.681 & 0.682\\
 & Transport & 15 & 0.560 & 0.555 & 0.547 & 0.544 & 0.584 & 0.579 & 0.551 & 0.538 & \textbf{0.530} & 0.562 & 0.543\\
 & Web/CloudOps & 20 & 0.599 & 0.588 & 0.594 & 0.580 & 0.604 & 0.586 & 0.562 & 0.544 & \textbf{0.533} & 0.580 & 0.582\\
\addlinespace[3pt]
\multirow{10}{*}{\rotatebox[origin=c]{90}{\textsf{\scriptsize Sampling}}} & 10 s & 6 & 0.759 & 0.733 & 0.740 & 0.737 & 0.734 & 0.703 & 0.638 & 0.580 & \textbf{0.549} & 0.696 & 0.679\\
 & 5 min & 12 & 0.584 & 0.577 & 0.580 & \textbf{0.564} & 0.598 & 0.589 & 0.573 & 0.572 & 0.568 & 0.586 & 0.591\\
 & 10 min & 6 & 0.682 & 0.683 & 0.669 & 0.685 & 0.712 & 0.672 & 0.666 & \textbf{0.656} & 0.658 & 0.685 & 0.720\\
 & 15 min & 12 & 0.716 & 0.709 & 0.705 & \textbf{0.703} & 0.729 & 0.719 & 0.711 & 0.709 & 0.708 & 0.718 & 0.737\\
 & hourly & 31 & 0.652 & 0.646 & 0.638 & 0.634 & 0.666 & 0.655 & 0.633 & 0.622 & \textbf{0.620} & 0.631 & 0.643\\
 & daily & 15 & 0.637 & 0.631 & 0.631 & \textbf{0.620} & 0.645 & 0.635 & 0.627 & 0.668 & 0.628 & 0.635 & 0.640\\
 & weekly & 8 & 0.733 & 0.724 & 0.722 & 0.701 & 0.733 & 0.735 & 0.719 & 0.709 & \textbf{0.687} & 0.714 & 0.720\\
 & monthly & 5 & 0.703 & 0.704 & 0.702 & \textbf{0.685} & 0.716 & 0.703 & 0.792 & 0.700 & 0.778 & 0.739 & 0.744\\
 & quarterly & 1 & 0.677 & 0.675 & 0.674 & 0.672 & 0.678 & 0.673 & 0.675 & \textbf{0.670} & 0.676 & 0.706 & 0.722\\
 & yearly & 1 & 0.753 & 0.754 & 0.759 & 0.747 & 0.750 & \textbf{0.745} & 0.753 & 0.746 & 0.783 & 0.823 & 0.793\\
\addlinespace[3pt]
\multirow{3}{*}{\rotatebox[origin=c]{90}{\textsf{\scriptsize Horizon}}} & short & 55 & 0.642 & 0.635 & 0.631 & \textbf{0.621} & 0.658 & 0.646 & 0.634 & 0.630 & \textbf{0.621} & 0.637 & 0.648\\
 & medium & 21 & 0.694 & 0.688 & 0.685 & 0.681 & 0.693 & 0.679 & 0.661 & 0.643 & \textbf{0.635} & 0.676 & 0.685\\
 & long & 21 & 0.707 & 0.700 & 0.697 & 0.693 & 0.711 & 0.701 & 0.691 & 0.686 & \textbf{0.684} & 0.694 & 0.700\\
\addlinespace[3pt]
\multirow{2}{*}{\rotatebox[origin=c]{90}{\textsf{\tiny Variates}}} & univariate & 54 & 0.648 & 0.643 & 0.637 & \textbf{0.634} & 0.667 & 0.656 & 0.648 & 0.643 & 0.639 & 0.655 & 0.658\\
 & multivariate & 43 & 0.690 & 0.681 & 0.682 & 0.669 & 0.689 & 0.676 & 0.656 & 0.646 & \textbf{0.635} & 0.661 & 0.679\\
\midrule
 & \textbf{All} & 97 & 0.667 & 0.660 & 0.657 & 0.649 & 0.677 & 0.665 & 0.651 & 0.644 & \textbf{0.637} & 0.658 & 0.667\\
 
\bottomrule
\end{tabular}
\end{table}

\Cref{fig:heat} compares each size with the Chronos-3 model of the same name. Tiny has the lower MASE in \nTinyHeatBetter\ of \nHeatGroups\ groups and Mini in \nMiniHeatBetter. The groups are uneven in size, and single configurations move the smallest ones. The dark blue cells of Small and Base come from monthly US births, with a MASE of \nRawBirthsCThreeSmall\ for Chronos-3 Small against \nRawBirthsSmall\ for TydFlow Small, and from M4 daily, with \nRawDailyCThreeBase\ for Chronos-3 Base against \nRawDailyBase\ for TydFlow Base. Series sampled every ten seconds are the weak spot of all four sizes (\cref{sec:anatomy}).

\subsection{Efficiency}
\label{sec:speed}

\begin{table}[t]
\centering\small
\caption{\textbf{The TydFlow 1.0 family.} Throughput: \nSpeedSeries\ series of \nSpeedHistory\ steps, horizon \nSpeedHorizon, all three patch sizes, on one laptop GPU (RTX 4060, 8\,GB). Memory is the peak allocation.}
\label{tab:sizes}
\begin{tabular}{@{}lrrrrrrrr@{}}
\toprule
 & Width & Blocks & Heads & Feed-forward & Parameters & Weights (MB) & Series/s & Memory (GiB)\\
\midrule
Tiny & 384 & 12 & 6 & 1{,}024 & 18{,}862{,}609 & 75 & 112 & 0.3\\
Mini & 576 & 16 & 9 & 1{,}536 & 52{,}750{,}961 & 211 & 82 & 0.5\\
Small & 768 & 24 & 12 & 2{,}048 & 135{,}101{,}521 & 540 & 49 & 1.0\\
Base & 1{,}024 & 32 & 16 & 2{,}752 & 315{,}711{,}374 & 1{,}263 & 27 & 2.1\\
 
\bottomrule
\end{tabular}
\end{table}

Reading a series at three patch sizes costs $\tfrac18+\tfrac1{16}+\tfrac1{32}\approx 0.22$ tokens per step, less than a single model with patches of four steps. On a laptop GPU, Tiny forecasts \nTinySpeed\ series per second and Base \nBaseSpeed\ (\cref{tab:sizes}), with \nSpeedHistory\ steps of history. All sizes run on eight gigabytes of memory in this setting. On the benchmark, groups of up to 128 series with long histories need a data-centre GPU.

\Needspace*{8\baselineskip}
\section{Analysis}
\label{sec:analysis}

\subsection{What the memory and the resolutions contribute}
\label{sec:memory}

\begin{figure}[t]
\centering
\begin{tikzpicture}
\begin{groupplot}[rep,group style={group size=2 by 1,horizontal sep=1.35cm},height=5.6cm]
\nextgroupplot[width=9.0cm,ybar stacked,bar width=10.5pt,ymin=0,ymax=100,xmin=-0.6,xmax=9.6,xtick={0,...,9},xticklabels={10 s,5 min,10 min,15 min,hourly,daily,weekly,monthly,quart.,yearly},x tick label style={rotate=40,anchor=east,font=\sfs},
  ylabel={Share of the median (\%)},title={\textcolor{deep}{a}\;\; Who writes the forecast (Tiny)},ymajorgrids,legend style={at={(0.5,-0.36)},anchor=north,legend columns=4,/tikz/every even column/.append style={column sep=5pt}},area legend]
\addplot[fill=mid!30,draw=white,line width=0.3pt] table[x=x,y=own,col sep=comma]{figures/data/usage.csv};
\addplot[fill=brick!85,draw=white,line width=0.3pt] table[x=x,y=calendar,col sep=comma]{figures/data/usage.csv};
\addplot[fill=brick!50,draw=white,line width=0.3pt] table[x=x,y=mean,col sep=comma]{figures/data/usage.csv};
\addplot[fill=brick!22,draw=white,line width=0.3pt] table[x=x,y=cycle,col sep=comma]{figures/data/usage.csv};
\legend{network,calendar partners,8/16/32-cycle means,last 1 and 4 cycles}
\nextgroupplot[width=7.3cm,xmin=-0.35,xmax=6.35,ymin=0,ymax=0.56,xtick={0,...,6},xticklabels={{1 h, day},{15 min, day},{1 h, week},{5 min, day},{15 min, week},{10 min, week},{5 min, week}},x tick label style={rotate=40,anchor=east,font=\sfs},
  ylabel={Error (1 = guessing the mean)},title={\textcolor{deep}{b}\;\; Repeating an unseen daily or weekly template},ymajorgrids,legend style={at={(0.5,-0.36)},anchor=north,legend columns=2,/tikz/every even column/.append style={column sep=5pt}}]
\addplot[deep,line width=1.0pt,dashed,mark=o,mark size=1.7pt,mark options={solid,fill=white}] table[x=x,y=base_off,col sep=comma]{figures/data/copy.csv};
\addplot[deep,line width=1.4pt,mark=*,mark size=1.9pt,mark options={fill=deep,draw=white,line width=0.4pt}] table[x=x,y=base_on,col sep=comma]{figures/data/copy.csv};
\addplot[brick,line width=1.0pt,dashed,mark=square,mark size=1.5pt,mark options={solid,fill=white}] table[x=x,y=tiny_off,col sep=comma]{figures/data/copy.csv};
\addplot[brick,line width=1.4pt,mark=square*,mark size=1.7pt,mark options={fill=brick,draw=white,line width=0.4pt}] table[x=x,y=tiny_on,col sep=comma]{figures/data/copy.csv};
\legend{Base without memory,Base,Tiny without memory,Tiny}
\end{groupplot}
\end{tikzpicture}
\caption{\textbf{Copies write more than a quarter of the forecast, and they keep long cycles sharp.} (a) Average weight of each source in the median of Tiny on the \nNConfig\ validation configurations; the network itself writes the rest. (b) \nCopySeries\ random templates with the length of a day or a week, repeated 3.4 times with 10\% noise; mean error over the next \nCopyHorizon\ steps. Dashed: same weights with all copied sources switched off.}
\label{fig:memory}
\end{figure}
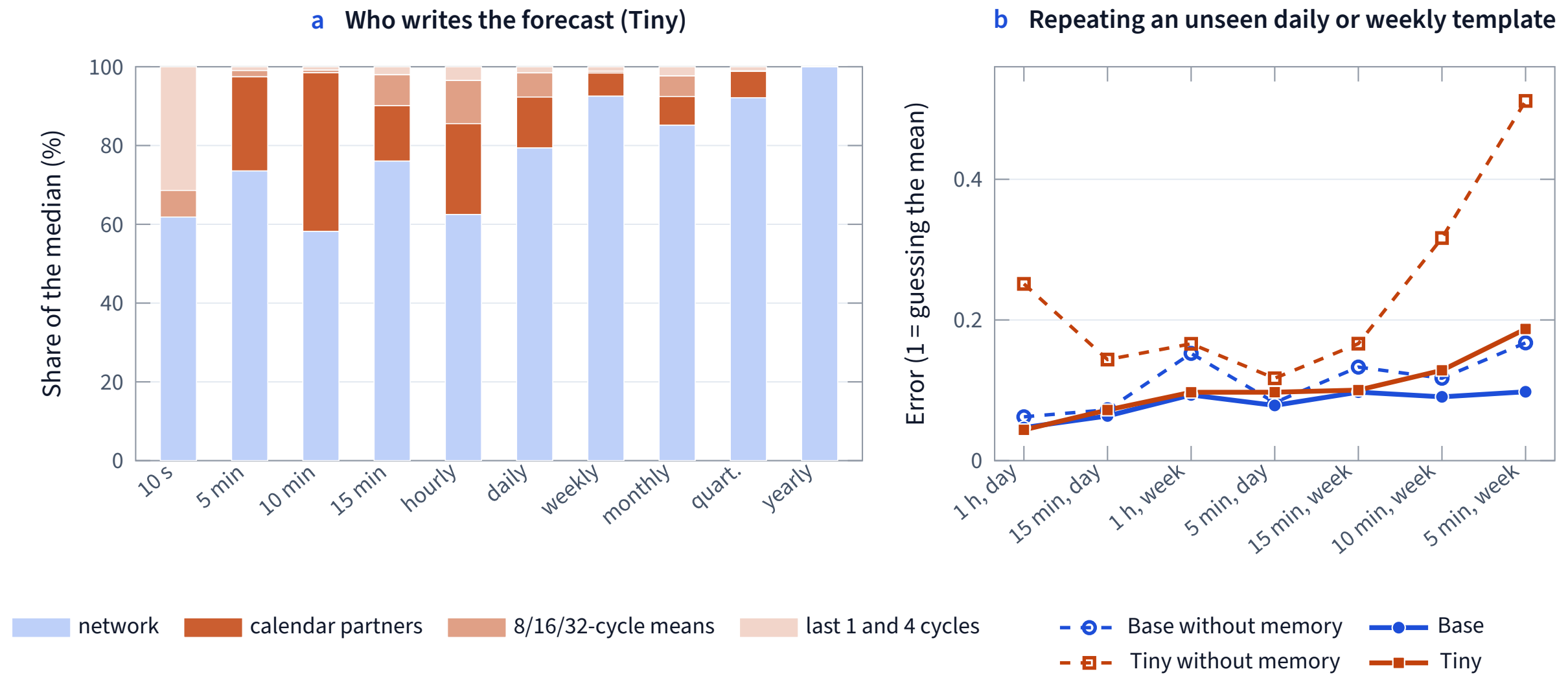

\begin{figure}[t]
\centering
\begin{tikzpicture}
\newcommand{\kolabel}[5]{\node[anchor=east,font=\sfs,text=ink] at (axis cs:-10.5,#1) {#2}; \node[anchor=east,font=\sfs\bfseries,text=ink] at (axis cs:13.3,#1) {#3}; \node[anchor=east,font=\sfs,text=slate] at (axis cs:15.6,#1) {#4}; \node[anchor=west,font=\sft,text=brick,inner sep=1pt] at (axis cs:10.1,#1) {#5};}
\begin{axis}[rep,clip=false,width=10.9cm,height=6.6cm,xmin=-10,xmax=10,ymin=-11.9,ymax=-0.3,ytick=\empty,xtick={-10,-5,0,5,10},xlabel={Log-change of the validation MASE (\%); right of zero: the part helps},xmajorgrids,axis y line=none,axis x line*=bottom]
\addplot[slate,line width=0.6pt] coordinates {(0,-11.9) (0,-0.3)};
\addplot[only marks,mark=|,mark size=2.9pt,mark options={mid,line width=0.55pt,opacity=0.42}] table[x=v,y=y,col sep=comma]{figures/data/knockout_points.csv};
\addplot[only marks,mark=*,mark size=2.5pt,mark options={fill=brick,draw=white,line width=0.5pt}] table[x=mean,y=y,col sep=comma]{figures/data/knockout.csv};
\input{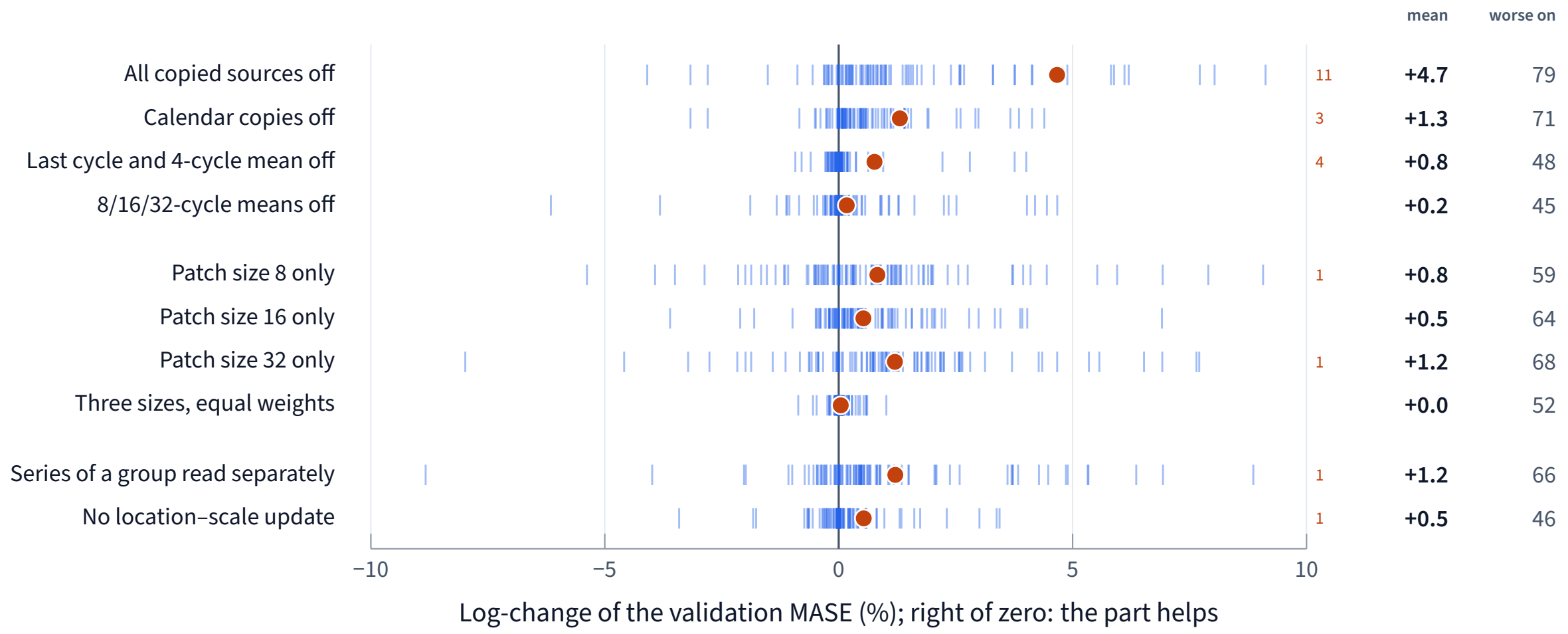}
\node[anchor=east,font=\sffamily\bfseries\tiny,text=slate] at (axis cs:13.3,0.35) {mean};
\node[anchor=east,font=\sffamily\bfseries\tiny,text=slate] at (axis cs:15.6,0.35) {worse on};
\end{axis}
\end{tikzpicture}
\caption{\textbf{The memory contributes most, and three resolutions beat any single one.} One part of the released Tiny is switched off at inference, without retraining. Each tick is one of \nNConfig\ validation configurations, dots are means, and numbers at the right edge count configurations beyond the axis. Columns: mean change of MASE in log-percentage points (\cref{sec:eval}), and the number of configurations that get worse.}
\label{fig:knockout}
\end{figure}

On average, copied values carry \nCopyMean\% of the median of Tiny. The share follows the nature of the data: \nCopySolar\% for solar power and \nCopyElectricity\% for electricity, \nCopySeattle\% for the road speeds of Seattle, and next to nothing for yearly series (\cref{fig:memory}a). Without copies the validation error rises by \nKoNoMemoryAbs\% on average and on \nKoNoMemoryWorse\ of \nNConfig\ configurations (\cref{fig:knockout}), most of all on hourly M4 series and daily births. The network was trained with the memory at hand, so this measures how much the finished model relies on it. What a network without memory can learn depends on its size: in training comparisons, copied cycles lowered the error of a small, briefly trained network by about \nCopyTrainSmall\%, whereas for a fully trained \nMiniParams M network the mean gain across all \nNConfig\ validation configurations (many of which are short or non-periodic) was \nCopyTrainMini\%, within the single-seed noise band (\cref{sec:ablation}); the memory's main advantage emerges on long repeating cycles and at smaller parameter counts.

\Cref{fig:memory}b isolates the mechanism. The template is random, so nothing learned about typical daily shapes helps. With the memory, Tiny repeats a week of five-minute data, 2{,}016 steps, with an error of \nCopyWeekTinyOn; without it the error is \nCopyWeekTinyOff. Base copies through attention far better than Tiny, and the memory still improves it. Copying is a skill that larger networks learn and small ones can be given, which fits the strong results of Tiny.

The calendar matters here. A period that is neither a day, a week nor a year must first be found by the spectral test, and with only 3.4 cycles of a random template the test finds \nFoundDay\% of the periods of 24 steps but none of 500 steps or more. The network then has to copy by attention alone. At a period of 4{,}032 steps Tiny reaches an error of \nAttnTiny\ and Base \nAttnBase.

Reading at three resolutions lowers the error against each single patch size, by \nKoOnlyEightAbs\%, \nKoOnlySixteenAbs\% and \nKoOnlyThirtytwoAbs\% for patches of 8, 16 and 32 steps. Averaging the three with equal weights gives almost the same result as weighting by band width. The gain comes from having three readings, not from how they are weighted. Reading related series together is worth \nKoSeparateSeriesAbs\%.

\subsection{What helped in training, and what did not}
\label{sec:ablation}

\begin{figure}[t]
\centering
\begin{tikzpicture}
\newcommand{\abllabel}[5]{\node[anchor=east,font=\sfs,text=ink] at (axis cs:-2.75,#1) {#2\ifx\relax#3\relax\else\;\textcolor{slate}{\tiny #3}\fi}; \node[anchor=east,font=\sfs,text=ink] at (axis cs:5.75,#1) {#4}; \node[anchor=east,font=\sfs,text=slate] at (axis cs:6.75,#1) {#5};}
\begin{axis}[rep,clip=false,width=9.0cm,height=8.9cm,xmin=-2.65,xmax=4.7,ymin=-18.9,ymax=-0.2,ytick=\empty,xtick={-2,-1,0,1,2,3,4},xlabel={Log-change of the validation MASE (\%); left of zero is better},xmajorgrids,axis y line=none,axis x line*=bottom]
\fill[mist!70] (axis cs:-\nSeedRMS,-18.9) rectangle (axis cs:\nSeedRMS,-0.2);
\addplot[slate,line width=0.6pt] coordinates {(0,-18.9) (0,-0.2)};
\addplot[only marks,mark=*,mark size=2pt,slate,mark options={fill=white,draw=slate,line width=0.7pt},error bars/.cd,x dir=both,x explicit,error mark options={draw=none},error bar style={line width=0.9pt,slate!60}] table[x=mean,y=y,x error plus=plus,x error minus=minus,col sep=comma]{figures/data/ablation_0.csv};
\addplot[only marks,mark=*,mark size=2.3pt,deep,mark options={fill=deep,draw=white,line width=0.4pt},error bars/.cd,x dir=both,x explicit,error mark options={draw=none},error bar style={line width=1.2pt,mid!60}] table[x=mean,y=y,x error plus=plus,x error minus=minus,col sep=comma]{figures/data/ablation_1.csv};
\input{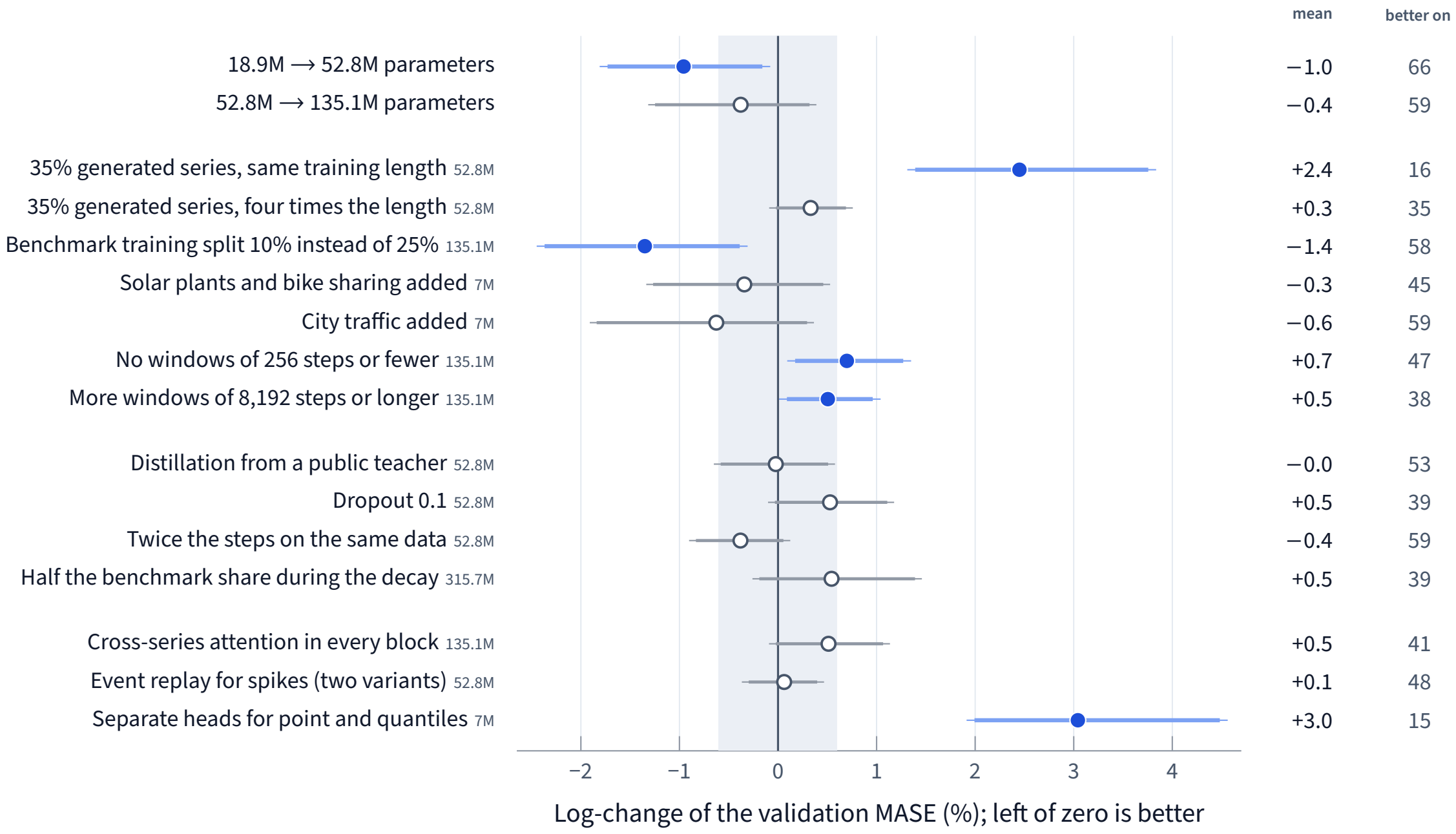}
\node[anchor=east,font=\sffamily\bfseries\tiny,text=slate] at (axis cs:5.75,0.35) {mean};
\node[anchor=east,font=\sffamily\bfseries\tiny,text=slate] at (axis cs:6.95,0.35) {better on};
\end{axis}
\end{tikzpicture}
\caption{\textbf{Size and a smaller benchmark share helped; generated data, a teacher and more elaborate attention did not.} Each row changes one thing against its control run and shows the mean change of the validation MASE in log-percentage points (\cref{sec:eval}) over \nNConfig\ configurations with a 95\% interval from resampling data sets, and the number of configurations that improve. Blue: interval excludes zero. Grey band: typical difference between two runs that differ only in the random seed.}
\label{fig:ablation}
\end{figure}

We tested design choices one at a time against control runs of the same length. \Cref{fig:ablation} shows the ones that shaped the final recipe, all measured on validation windows. Two runs that differ only in their seed are typically \nSeedRMS\% apart (root mean square of \nSeedPairs\ pairs), which sets the scale for reading the figure.

\paragraph{Generated data had to be paid for} Replacing 35\% of the draws by series from random generators raised the error by \nAblSynSameAbs\% at equal training length and improved only \nAblSynSameBetter\ configurations. With four times the training length the gap closed to \nAblSynLongAbs\%, still without a gain. Generated series taught our network nothing that real series did not teach faster, so we left them out. This result holds for our generators; Chronos-2, TimesFM and TiRex were trained on such data with success \citep{chronos2,timesfm,tirex}.

\paragraph{Missing kinds of real data helped where they were missing} Adding simulated solar plants and public bike counts lowered the error on the \nSolarN\ solar configurations by \nSolarFamilyAbs\%. Adding city traffic lowered the error on the Madrid traffic data by \nCityFamilyAbs\%, on all \nCityN\ configurations. The effect on the overall mean is small, because each addition concerns few configurations.

\paragraph{Less of the benchmark, not more} Lowering the share of the benchmark's own training split from 25\% to 10\% improved the validation error by \nAblGiftAbs\%. Its series are few and repeat quickly, and a large share leads to overfitting. No share at all was \nGiftZero\% worse in a small and short run. Tiny, Mini and Small use \nGiftShare\%, while Base uses \nBaseGiftLow\%--\nBaseGiftHigh\% across its three stages (\cref{tab:recipe}).

\paragraph{Short windows are needed, long ones are not for every token} Leaving out windows of 256 steps or fewer cost \nAblShortAbs\%, although they are only a few per cent of the draws: yearly to daily series are short. Shifting more tokens to windows beyond 8{,}192 steps cost \nAblLongAbs\%.

\paragraph{What we dropped} Distillation from a strong public teacher changed nothing. Dropout, cross-series attention in every block instead of every fourth, and a dedicated replay of past spikes did not help. Separate output heads for the median and the quantiles were clearly worse (\nAblHeads\%). Twice the training steps on the same data gave \nAblSteps\%, within the range of a seed.

\subsection{Where the best model is ahead}
\label{sec:anatomy}

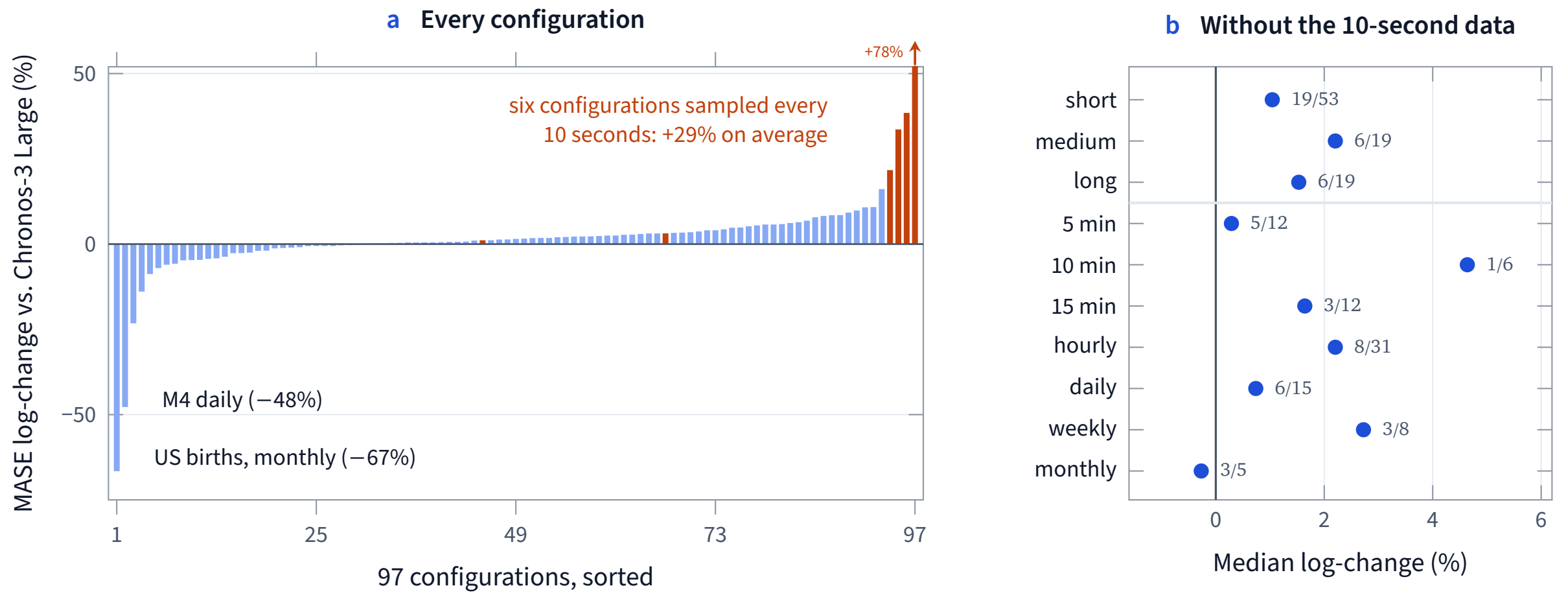
\begin{figure}[t]
\centering
\begin{tikzpicture}
\begin{groupplot}[rep,group style={group size=2 by 1,horizontal sep=2.1cm},height=6.0cm]
\nextgroupplot[width=9.9cm,ybar,bar width=1.7pt,bar shift=0pt,xmin=0,xmax=98,ymin=-75,ymax=52,xtick={1,25,49,73,97},xlabel={97 configurations, sorted},ylabel={MASE log-change vs.\ Chronos-3 Large (\%)},ymajorgrids,title={\textcolor{deep}{a}\;\; Every configuration}]
\addplot[fill=mid!55,draw=none] table[x=order,y=change,col sep=comma]{figures/data/anatomy_rest.csv};
\addplot[fill=brick,draw=none] table[x=order,y=change,col sep=comma]{figures/data/anatomy_10s.csv};
\draw[slate,line width=0.5pt] (axis cs:0,0) -- (axis cs:98,0);
\node[anchor=west,font=\sfs,text=ink] at (axis cs:4,-63) {US births, monthly (\nAnatomyBestA\%)};
\node[anchor=west,font=\sfs,text=ink] at (axis cs:5,-46) {M4 daily (\nAnatomyBestB\%)};
\node[anchor=east,font=\sfs,text=brick,align=right] at (axis cs:88,36) {six configurations sampled every\\10 seconds: \nAnatomyTen\% on average};
\coordinate (cut) at (axis cs:97,52);
\nextgroupplot[width=5.9cm,xmin=-1.6,xmax=6.2,ymin=0.3,ymax=10.8,ytick={1,...,10},yticklabels={monthly,weekly,daily,hourly,15 min,10 min,5 min,long,medium,short},y tick label style={font=\sfs,color=ink},xlabel={Median log-change (\%)},xmajorgrids,title={\textcolor{deep}{b}\;\; Without the 10-second data}]
\addplot[slate,line width=0.6pt] coordinates {(0,0.3) (0,10.8)};
\addplot[mist,line width=0.8pt] coordinates {(-1.6,7.5) (6.2,7.5)};
\addplot[only marks,mark=*,mark size=2.4pt,mark options={fill=deep,draw=white,line width=0.4pt},visualization depends on={value \thisrow{better}\as\bb},visualization depends on={value \thisrow{n}\as\nn},nodes near coords={\pgfmathprintnumber[int trunc]{\bb}/\pgfmathprintnumber[int trunc]{\nn}},nodes near coords style={font=\sft,text=slate,anchor=west,xshift=2pt}] table[x=median,y=y,col sep=comma]{figures/data/anatomy_groups.csv};
\end{groupplot}
\draw[brick,line width=0.7pt,-{Stealth[length=3.2pt,width=3.4pt]}] ([yshift=0.6pt]cut) -- ([yshift=7.5pt]cut);
\node[anchor=east,font=\sft,text=brick,inner sep=1pt] at ([xshift=-2.2pt,yshift=4.4pt]cut) {\nAnatomyWorst\%};
\end{tikzpicture}
\caption{\textbf{Six configurations explain the mean gap to Chronos-3 Large.} (a) Log-percentage MASE change (\cref{sec:eval}) of TydFlow Base relative to Chronos-3 Large, one bar per test configuration; the rightmost bar (\nAnatomyWorst\%) extends beyond the axis. (b) Median log-change per group without the six 10-second configurations; the numbers count the configurations on which TydFlow Base is better.}
\label{fig:anatomy}
\end{figure}

Averaged over all configurations, Base is \nBaseLargeDiffAbs\% behind Chronos-3 Large, a model \nBaseVsCThreeLargeParams\ times its size. \Cref{fig:anatomy} shows how this mean arises. On the \nAnatomyNTen\ configurations sampled every ten seconds, machine metrics with irregular load and sudden jumps, Base is \nAnatomyTenAbs\% behind. On the other \nAnatomyNRest\ the mean difference is \nAnatomyRestMean\%. That balance contains two large wins, monthly births and M4 daily, where Chronos-3 Large is unusually weak. The typical configuration is \nAnatomyRestMedianAbs\% behind, and Base is better on \nAnatomyRestWins\ of \nAnatomyNRest.

The two parts call for different work. The 10-second data reward something that size and data brought to Chronos-3: its error falls from \nTenCThreeTiny\ for Tiny to \nTenLarge\ for Large, while that of TydFlow hardly moves with size (\nTenTiny\ to \nTenBase). Our spike replay did not help either. More real high-frequency machine data and a better reading of the relations between metrics are the next candidates. The small and even gap on the rest is what one would expect from a model of a fifth of the size.

\section{Related work}
\label{sec:related}

\paragraph{Pretrained forecasting models} Early general models trained one transformer on many series: TimesFM \citep{timesfm} with a patched decoder, Chronos \citep{chronos} with quantised values, Moirai \citep{moirai} with masked encoding and any-variate attention, MOMENT \citep{moment}, Lag-Llama \citep{lagllama} and Time-MoE \citep{timemoe}. The current generation adds multivariate context, covariates and scale: Chronos-2 and 3 \citep{chronos2,chronos3}, TimesFM-3 \citep{timesfm3}, Moirai~2 \citep{moirai2}, Toto \citep{toto,toto2}, Timestral \citep{timestral}, TimeH2O \citep{timeh2o} and $t_0$ \citep{t0}. TiRex \citep{tirex} and FlowState \citep{flowstate} replace attention by recurrent or state-space layers and show how far small models can go. TydFlow keeps attention, takes over the idea of a state that is propagated through missing input, and invests in structure at the input and the output.

\paragraph{Symmetry and scale as priors} Group-equivariant networks build a symmetry into every layer \citep{groupeq}. For series, common practice removes location and scale by normalisation, while the sign is left to data augmentation or ignored. TydFlow treats the sign with the smallest possible group, two elements, at the cost of splitting each vector in two. Multi-scale designs mix several resolutions inside one trained network \citep{nhits,timemixer,pathformer}. We share all weights between the resolutions and fuse complete forecasts, so that each resolution can be used alone. Quantiles without crossing go back to restricted regression quantiles \citep{he1997}.

\paragraph{Copying from the past} Seasonal copying is the oldest baseline in forecasting \citep{hyndman}, and Autoformer \citep{autoformer} brought period detection into a transformer. Retrieval-augmented forecasters look for similar windows in a database \citep{raf,raft,timeraf}, in the spirit of nearest-neighbour language models \citep{knnlm}. The memory of TydFlow reads only the series itself, decides by time instead of similarity, needs no index, and lets the output layer weigh each copy by its past error.

\section{Limitations, reproducibility and release}
\label{sec:limits}

\paragraph{Limitations} The 10-second machine metrics of \cref{sec:anatomy} are the largest open problem. The spectral test needs more than a few cycles to find long periods outside the calendar (\cref{sec:memory}). In a quarter of the multivariate training windows some series are shown with their future, so the network has seen covariates, but the released interface does not offer them yet and we report no result. GIFT-Eval is one benchmark and our models have read its training split, so results on private data may differ. We did not measure zero-shot performance in the strict sense.

\paragraph{Reproducibility} One command recomputes all \nNConfig\ configurations and the eleven official metrics from the public weights. Each weight file is checked against its SHA-256 value before use. The repository contains the results per configuration, which \cref{app:full} lists for all sizes. All results, tables and plots of this report are generated by a script from these files, the leaderboard's snapshot and the training records.

\paragraph{Release} Code and weights of all four sizes are available under Apache-2.0 at \url{https://github.com/GuanqiaoChen/TydFlow} and \url{https://huggingface.co/chenguanqiao55/TydFlow-1.0}. The training code is not part of this release.

\Needspace*{17\baselineskip}
\section{Conclusion}
The results of TydFlow 1.0 suggest that structure can stand in for parameters. A transformer that respects the sign of a series, reads it at three resolutions and may copy from its past reaches fourth place on GIFT-Eval with \nBaseParams\ million parameters. With \nTinyParams\ million it ranks above a zero-shot model \nTinyVsTimesFMParams\ times its size. The analysis also shows where structure was not enough: irregular machine metrics at high frequency. That is where the next version starts.

\paragraph{Author contributions and acknowledgments} Guanqiao Chen conceived TydFlow 1.0, designed the architecture and pretraining pipeline, built the data curation, evaluation and analysis suite, trained and released all models, and wrote the report. Weiwei Jiang, Yusen Zheng and Qian Lin assisted with engineering discussions, coordination and manuscript feedback. Tianyu Shi and Chunhui Wang provided project supervision and resource coordination. Compute resources for pretraining and evaluation were supported by Effyic Technology Co., Ltd.

\bibliographystyle{unsrtnat}
{\small\setlength{\bibsep}{3pt plus 1pt}\bibliography{references}}

\begin{thebibliography}{45}
\providecommand{\natexlab}[1]{#1}
\providecommand{\url}[1]{\texttt{#1}}
\expandafter\ifx\csname urlstyle\endcsname\relax
  \providecommand{\doi}[1]{doi: #1}\else
  \providecommand{\doi}{doi: \begingroup \urlstyle{rm}\Url}\fi

\bibitem[Ansari et~al.(2024)Ansari, Stella, Turkmen, Zhang, Mercado, Shen,
  Shchur, Rangapuram, Arango, Kapoor, et~al.]{chronos}
Abdul~Fatir Ansari, Lorenzo Stella, Caner Turkmen, Xiyuan Zhang, Pedro Mercado,
  Huibin Shen, Oleksandr Shchur, Syama~Sundar Rangapuram, Sebastian~Pineda
  Arango, Shubham Kapoor, et~al.
\newblock {Chronos:} learning the language of time series.
\newblock \emph{arXiv preprint arXiv:2403.07815}, 2024.
\newblock URL \url{https://arxiv.org/abs/2403.07815}.

\bibitem[Ansari et~al.(2025)Ansari, Shchur, K{\"u}ken, Auer, Han, Mercado,
  Rangapuram, Shen, Stella, Zhang, et~al.]{chronos2}
Abdul~Fatir Ansari, Oleksandr Shchur, Jaris K{\"u}ken, Andreas Auer, Boran Han,
  Pedro Mercado, Syama~Sundar Rangapuram, Huibin Shen, Lorenzo Stella, Xiyuan
  Zhang, et~al.
\newblock {Chronos-2:} from univariate to universal forecasting.
\newblock \emph{arXiv preprint arXiv:2510.15821}, 2025.
\newblock URL \url{https://arxiv.org/abs/2510.15821}.

\bibitem[{Chronos Team}(2026)]{chronos3}
{Chronos Team}.
\newblock Introducing {Chronos-3}: Steering forecasts with natural language.
\newblock Amazon Science blog, December 4, 2026.
\newblock URL
  \url{https://www.amazon.science/blog/introducing-chronos-3-steering-forecasts-with-natural-language}.

\bibitem[Das et~al.(2023)Das, Kong, Sen, and Zhou]{timesfm}
Abhimanyu Das, Weihao Kong, Rajat Sen, and Yichen Zhou.
\newblock A decoder-only foundation model for time-series forecasting.
\newblock \emph{arXiv preprint arXiv:2310.10688}, 2023.
\newblock URL \url{https://arxiv.org/abs/2310.10688}.

\bibitem[Jain and Sen(2026)]{timesfm3}
Ayush Jain and Rajat Sen.
\newblock {TimesFM-3}: A zero-shot foundation model for multivariate
  forecasting.
\newblock Google Research blog, 2026.
\newblock URL
  \url{https://research.google/blog/timesfm-3-a-zero-shot-foundation-model-for-multivariate-forecasting/}.

\bibitem[Woo et~al.(2024)Woo, Liu, Kumar, Xiong, Savarese, and Sahoo]{moirai}
Gerald Woo, Chenghao Liu, Akshat Kumar, Caiming Xiong, Silvio Savarese, and
  Doyen Sahoo.
\newblock Unified training of universal time series forecasting {Transformers}.
\newblock \emph{arXiv preprint arXiv:2402.02592}, 2024.
\newblock URL \url{https://arxiv.org/abs/2402.02592}.

\bibitem[Liu et~al.(2025{\natexlab{a}})Liu, Aksu, Liu, Liu, Yan, Pham,
  Savarese, Sahoo, Xiong, and Li]{moirai2}
Chenghao Liu, Taha Aksu, Juncheng Liu, Xu~Liu, Hanshu Yan, Quang Pham, Silvio
  Savarese, Doyen Sahoo, Caiming Xiong, and Junnan Li.
\newblock Moirai {2.0:} when less is more for time series forecasting.
\newblock \emph{arXiv preprint arXiv:2511.11698}, 2025{\natexlab{a}}.
\newblock URL \url{https://arxiv.org/abs/2511.11698}.

\bibitem[Cohen et~al.(2024)Cohen, Khwaja, Wang, Masson, Ram{\'e}, Doubli, and
  Abou-Amal]{toto1}
Ben Cohen, Emaad Khwaja, Kan Wang, Charles Masson, Elise Ram{\'e}, Youssef
  Doubli, and Othmane Abou-Amal.
\newblock Toto: Time series optimized {Transformer} for observability.
\newblock \emph{arXiv preprint arXiv:2407.07874}, 2024.
\newblock URL \url{https://arxiv.org/abs/2407.07874}.

\bibitem[Cohen et~al.(2025)Cohen, Khwaja, Doubli, Lemaachi, Lettieri, Masson,
  Miccinilli, Ram{\'e}, Ren, Rostamizadeh, et~al.]{toto}
Ben Cohen, Emaad Khwaja, Youssef Doubli, Salahidine Lemaachi, Chris Lettieri,
  Charles Masson, Hugo Miccinilli, Elise Ram{\'e}, Qiqi Ren, Afshin
  Rostamizadeh, et~al.
\newblock This time is different: An observability perspective on time series
  foundation models.
\newblock \emph{arXiv preprint arXiv:2505.14766}, 2025.
\newblock URL \url{https://arxiv.org/abs/2505.14766}.

\bibitem[Khwaja et~al.(2026)Khwaja, Lettieri, Woo, Belouadah, Cenac, Jarry,
  Paquin, Zhao, Zhukov, Abou-Amal, et~al.]{toto2}
Emaad Khwaja, Chris Lettieri, Gerald Woo, Eden Belouadah, Marc Cenac, Guillaume
  Jarry, Enguerrand Paquin, Xunyi Zhao, Viktoriya Zhukov, Othmane Abou-Amal,
  et~al.
\newblock Toto {2.0:} time series forecasting enters the scaling era.
\newblock \emph{arXiv preprint arXiv:2605.20119}, 2026.
\newblock URL \url{https://arxiv.org/abs/2605.20119}.

\bibitem[Petralia et~al.(2026)Petralia, Gavaudan, Joosen, Goffinet, Kurle,
  Ouahidi, Bendou, Bounhar, Somani, Kabra, et~al.]{timestral}
Adrien Petralia, Alexandre Gavaudan, Artjom Joosen, Etienne Goffinet, Richard
  Kurle, Yassine~El Ouahidi, Yassir Bendou, Abdelaziz Bounhar, Abhijeet Somani,
  Aditi Kabra, et~al.
\newblock {Timestral}.
\newblock \emph{arXiv preprint arXiv:2610.37585}, 2026.
\newblock URL \url{https://arxiv.org/abs/2610.37585}.

\bibitem[Murray et~al.(2026)Murray, Artley, Ozturk, Fink, Landry, M{\"u}ller,
  Grellier, Pfeiffer, and Ambati]{timeh2o}
Branden Murray, Brendan Artley, Fatih Ozturk, Laura Fink, Mark Landry, Mathias
  M{\"u}ller, Olivier Grellier, Pascal Pfeiffer, and Sri~Satish Ambati.
\newblock {TimeH2O:} a foundation model for time series forecasting.
\newblock \emph{arXiv preprint arXiv:2612.13597}, 2026.
\newblock URL \url{https://arxiv.org/abs/2612.13597}.

\bibitem[Wen et~al.(2026)Wen, Gifford, Reddy, Nguyen, Kalagnanam, and
  Julius]{generic}
Yunshi Wen, Wesley~M. Gifford, Chandra Reddy, Lam~M. Nguyen, Jayant Kalagnanam,
  and Anak~Agung Julius.
\newblock Revisiting the generic {Transformer:} deconstructing a strong
  baseline for time series foundation models.
\newblock \emph{arXiv preprint arXiv:2602.06909}, 2026.
\newblock URL \url{https://arxiv.org/abs/2602.06909}.

\bibitem[Aksu et~al.(2024)Aksu, Woo, Liu, Liu, Liu, Savarese, Xiong, and
  Sahoo]{gifteval}
Taha Aksu, Gerald Woo, Juncheng Liu, Xu~Liu, Chenghao Liu, Silvio Savarese,
  Caiming Xiong, and Doyen Sahoo.
\newblock {GIFT-Eval:} a benchmark for general time series forecasting model
  evaluation.
\newblock \emph{arXiv preprint arXiv:2410.10393}, 2024.
\newblock URL \url{https://arxiv.org/abs/2410.10393}.

\bibitem[Cupr(2026)]{zitra}
Tomas Cupr.
\newblock {Zitra-Titan-3.5}: {Apache-2.0} multi-architecture zero-shot
  time-series foundation model.
\newblock Model card, 2026.
\newblock URL \url{https://huggingface.co/tomcupr/Zitra-Titan-3.5}.

\bibitem[Henry et~al.(2020)Henry, Dachapally, Pawar, and Chen]{qknorm}
Alex Henry, Prudhvi~Raj Dachapally, Shubham Pawar, and Yuxuan Chen.
\newblock {Query-Key} normalization for {Transformers}.
\newblock \emph{arXiv preprint arXiv:2010.04245}, 2020.
\newblock URL \url{https://arxiv.org/abs/2010.04245}.

\bibitem[Zhang and Sennrich(2019)]{rmsnorm}
Biao Zhang and Rico Sennrich.
\newblock Root mean square layer normalization.
\newblock \emph{arXiv preprint arXiv:1910.07467}, 2019.
\newblock URL \url{https://arxiv.org/abs/1910.07467}.

\bibitem[Su et~al.(2021)Su, Lu, Pan, Murtadha, Wen, and Liu]{rope}
Jianlin Su, Yu~Lu, Shengfeng Pan, Ahmed Murtadha, Bo~Wen, and Yunfeng Liu.
\newblock {RoFormer:} enhanced {Transformer} with rotary position embedding.
\newblock \emph{arXiv preprint arXiv:2104.09864}, 2021.
\newblock URL \url{https://arxiv.org/abs/2104.09864}.

\bibitem[He(1997)]{he1997}
Xuming He.
\newblock Quantile curves without crossing.
\newblock \emph{The American Statistician}, 51\penalty0 (2):\penalty0 186--192,
  1997.
\newblock \doi{10.1080/00031305.1997.10473959}.

\bibitem[Tire et~al.(2024)Tire, Taga, Ildiz, and Oymak]{raf}
Kutay Tire, Ege~Onur Taga, Muhammed~Emrullah Ildiz, and Samet Oymak.
\newblock Retrieval augmented time series forecasting.
\newblock \emph{arXiv preprint arXiv:2411.08249}, 2024.
\newblock URL \url{https://arxiv.org/abs/2411.08249}.

\bibitem[Han et~al.(2025)Han, Lee, Cha, Arik, and Yoon]{raft}
Sungwon Han, Seungeon Lee, Meeyoung Cha, Sercan~O Arik, and Jinsung Yoon.
\newblock Retrieval augmented time series forecasting.
\newblock \emph{arXiv preprint arXiv:2505.04163}, 2025.
\newblock URL \url{https://arxiv.org/abs/2505.04163}.

\bibitem[Zhang et~al.(2024)Zhang, Xu, Zhang, Zhang, Wang, Bian, and
  Tan]{timeraf}
Huanyu Zhang, Chang Xu, Yi-Fan Zhang, Zhang Zhang, Liang Wang, Jiang Bian, and
  Tieniu Tan.
\newblock {TimeRAF:} {Retrieval-Augmented} foundation model for zero-shot time
  series forecasting.
\newblock \emph{arXiv preprint arXiv:2412.20810}, 2024.
\newblock URL \url{https://arxiv.org/abs/2412.20810}.

\bibitem[Hersbach et~al.(2020)Hersbach, Bell, Berrisford, Hirahara,
  Hor{\'a}nyi, Mu{\~n}oz-Sabater, Nicolas, Peubey, Radu, Schepers,
  et~al.]{era5}
Hans Hersbach, Bill Bell, Paul Berrisford, Shoji Hirahara, Andr{\'a}s
  Hor{\'a}nyi, Joaqu{\'i}n Mu{\~n}oz-Sabater, Julien Nicolas, Carole Peubey,
  Raluca Radu, Dinand Schepers, et~al.
\newblock The {ERA5} global reanalysis.
\newblock \emph{Quarterly Journal of the Royal Meteorological Society},
  146\penalty0 (730):\penalty0 1999--2049, 2020.
\newblock \doi{10.1002/qj.3803}.

\bibitem[Eyring et~al.(2016)Eyring, Bony, Meehl, Senior, Stevens, Stouffer, and
  Taylor]{cmip6}
Veronika Eyring, Sandrine Bony, Gerald~A. Meehl, Catherine~A. Senior, Bjorn
  Stevens, Ronald~J. Stouffer, and Karl~E. Taylor.
\newblock Overview of the coupled model intercomparison project phase {6}
  {(CMIP6)} experimental design and organization.
\newblock \emph{Geoscientific Model Development}, 9\penalty0 (5):\penalty0
  1937--1958, 2016.
\newblock \doi{10.5194/gmd-9-1937-2016}.

\bibitem[{Abel AI Lab}(2026)]{simons}
{Abel AI Lab}.
\newblock {Simons}: Building open time series foundation models through
  auto-research.
\newblock Model and data cards, 2026.
\newblock URL \url{https://huggingface.co/abel-lab/Simons-297M}.

\bibitem[Islam et~al.(2024)Islam, Rakha, Pourmajidi, Sivaloganathan,
  Steinbacher, and Miranskyy]{ibmcloud}
Mohammad~Saiful Islam, Mohamed~Sami Rakha, William Pourmajidi, Janakan
  Sivaloganathan, John Steinbacher, and Andriy Miranskyy.
\newblock Dataset for the paper "anomaly detection in {Large-Scale} cloud
  systems: An industry case and dataset".
\newblock Zenodo data set, 2024.

\bibitem[Chu et~al.(2024)Chu, Hofst{\"a}tter, Ilager, Talluri, Kampert,
  Podareanu, Duplyakin, Brandic, and Iosup]{surflisa}
Xiaoyu Chu, Daniel Hofst{\"a}tter, Shashikant Ilager, Sacheendra Talluri,
  Duncan Kampert, Damian Podareanu, Dmitry Duplyakin, Ivona Brandic, and
  Alexandru Iosup.
\newblock Generic and {ML} workloads in an {HPC} datacenter.
\newblock Zenodo data set, 2024.

\bibitem[Su et~al.(2019)Su, Zhao, Niu, Liu, Sun, and Pei]{smd}
Ya~Su, Youjian Zhao, Chenhao Niu, Rong Liu, Wei Sun, and Dan Pei.
\newblock Robust anomaly detection for multivariate time series through
  stochastic recurrent neural network.
\newblock In \emph{Proceedings of the 25th ACM SIGKDD International Conference
  on Knowledge Discovery \& Data Mining}, pages 2828--2837, 2019.
\newblock \doi{10.1145/3292500.3330672}.

\bibitem[Meliani et~al.(2025)Meliani, Arora, Knopp, and Ksentini]{timetrack}
Abd~Elghani Meliani, Sagar Arora, Raymond Knopp, and Adlen Ksentini.
\newblock {TimeTrack:} {OAI} {CI/CD} cluster {TimeSeries} dataset.
\newblock Zenodo data set, 2025.

\bibitem[Liu et~al.(2025{\natexlab{b}})Liu, Su, Yao, Jiang, Lai, Du, Qin, Xu,
  Lu, Yan, et~al.]{muon}
Jingyuan Liu, Jianlin Su, Xingcheng Yao, Zhejun Jiang, Guokun Lai, Yulun Du,
  Yidao Qin, Weixin Xu, Enzhe Lu, Junjie Yan, et~al.
\newblock Muon is scalable for {LLM} training.
\newblock \emph{arXiv preprint arXiv:2502.16982}, 2025{\natexlab{b}}.
\newblock URL \url{https://arxiv.org/abs/2502.16982}.

\bibitem[Loshchilov and Hutter(2017)]{adamw}
Ilya Loshchilov and Frank Hutter.
\newblock Decoupled weight decay regularization.
\newblock \emph{arXiv preprint arXiv:1711.05101}, 2017.
\newblock URL \url{https://arxiv.org/abs/1711.05101}.

\bibitem[Gneiting and Raftery(2007)]{gneiting}
Tilmann Gneiting and Adrian~E Raftery.
\newblock Strictly proper scoring rules, prediction, and estimation.
\newblock \emph{Journal of the American Statistical Association}, 102\penalty0
  (477):\penalty0 359--378, 2007.
\newblock \doi{10.1198/016214506000001437}.

\bibitem[Auer et~al.(2025)Auer, Podest, Klotz, B{\"o}ck, Klambauer, and
  Hochreiter]{tirex}
Andreas Auer, Patrick Podest, Daniel Klotz, Sebastian B{\"o}ck, G{\"u}nter
  Klambauer, and Sepp Hochreiter.
\newblock {TiRex:} {Zero-Shot} forecasting across long and short horizons with
  enhanced {In-Context} learning.
\newblock \emph{arXiv preprint arXiv:2505.23719}, 2025.
\newblock URL \url{https://arxiv.org/abs/2505.23719}.

\bibitem[Goswami et~al.(2024)Goswami, Szafer, Choudhry, Cai, Li, and
  Dubrawski]{moment}
Mononito Goswami, Konrad Szafer, Arjun Choudhry, Yifu Cai, Shuo Li, and Artur
  Dubrawski.
\newblock {MOMENT:} a family of open time-series foundation models.
\newblock \emph{arXiv preprint arXiv:2402.03885}, 2024.
\newblock URL \url{https://arxiv.org/abs/2402.03885}.

\bibitem[Rasul et~al.(2023)Rasul, Ashok, Williams, Ghonia, Bhagwatkar,
  Khorasani, Bayazi, Adamopoulos, Riachi, Hassen, et~al.]{lagllama}
Kashif Rasul, Arjun Ashok, Andrew~Robert Williams, Hena Ghonia, Rishika
  Bhagwatkar, Arian Khorasani, Mohammad Javad~Darvishi Bayazi, George
  Adamopoulos, Roland Riachi, Nadhir Hassen, et~al.
\newblock {Lag-Llama:} towards foundation models for probabilistic time series
  forecasting.
\newblock \emph{arXiv preprint arXiv:2310.08278}, 2023.
\newblock URL \url{https://arxiv.org/abs/2310.08278}.

\bibitem[Shi et~al.(2024)Shi, Wang, Nie, Li, Ye, Wen, and Jin]{timemoe}
Xiaoming Shi, Shiyu Wang, Yuqi Nie, Dianqi Li, Zhou Ye, Qingsong Wen, and Ming
  Jin.
\newblock {Time-MoE:} {Billion-Scale} time series foundation models with
  mixture of experts.
\newblock \emph{arXiv preprint arXiv:2409.16040}, 2024.
\newblock URL \url{https://arxiv.org/abs/2409.16040}.

\bibitem[Meyer et~al.(2026)Meyer, Sole, Xiang, Li, Franceschino,
  Quera-Bofarull, Scholl, Fainberg, and N{\'e}giar]{t0}
Lucas Meyer, Claudio Sole, Huikan Xiang, Nicolas Li, Lucas Franceschino, Arnau
  Quera-Bofarull, Maarten~P. Scholl, Joachim Fainberg, and Geoffrey N{\'e}giar.
\newblock {$t_0$:} a {Time-Series} foundation model for forecasting with
  context.
\newblock \emph{arXiv preprint arXiv:2609.24559}, 2026.
\newblock URL \url{https://arxiv.org/abs/2609.24559}.

\bibitem[Graf et~al.(2025)Graf, Ortner, Wo{\'z}niak, and Pantazi]{flowstate}
Lars Graf, Thomas Ortner, Stanis{\l}aw Wo{\'z}niak, and Angeliki Pantazi.
\newblock {FlowState:} {Sampling-Rate-Equivariant} {Time-Series} forecasting.
\newblock \emph{arXiv preprint arXiv:2508.05287}, 2025.
\newblock URL \url{https://arxiv.org/abs/2508.05287}.

\bibitem[Cohen and Welling(2016)]{groupeq}
Taco~S. Cohen and Max Welling.
\newblock Group equivariant convolutional networks.
\newblock \emph{arXiv preprint arXiv:1602.07576}, 2016.
\newblock URL \url{https://arxiv.org/abs/1602.07576}.

\bibitem[Challu et~al.(2022)Challu, Olivares, Oreshkin, Garza,
  Mergenthaler-Canseco, and Dubrawski]{nhits}
Cristian Challu, Kin~G. Olivares, Boris~N. Oreshkin, Federico Garza, Max
  Mergenthaler-Canseco, and Artur Dubrawski.
\newblock {N-HiTS:} neural hierarchical interpolation for time series
  forecasting.
\newblock \emph{arXiv preprint arXiv:2201.12886}, 2022.
\newblock URL \url{https://arxiv.org/abs/2201.12886}.

\bibitem[Wang et~al.(2024)Wang, Wu, Shi, Hu, Luo, Ma, Zhang, and
  Zhou]{timemixer}
Shiyu Wang, Haixu Wu, Xiaoming Shi, Tengge Hu, Huakun Luo, Lintao Ma, James~Y.
  Zhang, and Jun Zhou.
\newblock {TimeMixer:} decomposable multiscale mixing for time series
  forecasting.
\newblock \emph{arXiv preprint arXiv:2405.14616}, 2024.
\newblock URL \url{https://arxiv.org/abs/2405.14616}.

\bibitem[Chen et~al.(2024)Chen, Zhang, Cheng, Shu, Wang, Wen, Yang, and
  Guo]{pathformer}
Peng Chen, Yingying Zhang, Yunyao Cheng, Yang Shu, Yihang Wang, Qingsong Wen,
  Bin Yang, and Chenjuan Guo.
\newblock Pathformer: Multi-scale {Transformers} with adaptive pathways for
  time series forecasting.
\newblock \emph{arXiv preprint arXiv:2402.05956}, 2024.
\newblock URL \url{https://arxiv.org/abs/2402.05956}.

\bibitem[Hyndman and Koehler(2006)]{hyndman}
Rob~J. Hyndman and Anne~B. Koehler.
\newblock Another look at measures of forecast accuracy.
\newblock \emph{International Journal of Forecasting}, 22\penalty0
  (4):\penalty0 679--688, 2006.
\newblock \doi{10.1016/j.ijforecast.2006.03.001}.

\bibitem[Wu et~al.(2021)Wu, Xu, Wang, and Long]{autoformer}
Haixu Wu, Jiehui Xu, Jianmin Wang, and Mingsheng Long.
\newblock Autoformer: Decomposition {Transformers} with {Auto-Correlation} for
  {Long-Term} series forecasting.
\newblock \emph{arXiv preprint arXiv:2106.13008}, 2021.
\newblock URL \url{https://arxiv.org/abs/2106.13008}.

\bibitem[Khandelwal et~al.(2019)Khandelwal, Levy, Jurafsky, Zettlemoyer, and
  Lewis]{knnlm}
Urvashi Khandelwal, Omer Levy, Dan Jurafsky, Luke Zettlemoyer, and Mike Lewis.
\newblock Generalization through memorization: Nearest neighbor language
  models.
\newblock \emph{arXiv preprint arXiv:1911.00172}, 2019.
\newblock URL \url{https://arxiv.org/abs/1911.00172}.

\end{thebibliography}

\clearpage
\appendix
\section{Hyper-parameters}
\label{app:hyper}

\begin{table}[h]
\centering\footnotesize
\caption{\textbf{Settings that differ between the sizes.} All values are read from the released checkpoints.}
\label{tab:recipe}
\begin{tabular}{@{}lcccc@{}}
\toprule
 & Tiny & Mini & Small & Base\\
\midrule
Peak learning rate, AdamW (Muon: ten times) & $1.41\times 10^{-3}$ & $9.38\times 10^{-4}$ & $7.03\times 10^{-4}$ & $5.00\times 10^{-4}$\\
Constant-rate steps (incl.\ 2{,}000 warm-up) & 10{,}000 & 10{,}000 & 10{,}000 & 10{,}000 + 6{,}000\\
Linear-decay steps & 4{,}000 & 4{,}000 & 4{,}000 & 4{,}000\\
Patch tokens read ($\times 10^9$) & 1.38 & 1.38 & 1.38 & 1.97\\
Benchmark training split, share of draws (\%) & 12.5 & 12.5 & 12.5 & 8--13 / 6.5 / 13\\
Long-cycle means as copy sources & 8, 16, 32 & 8, 16, 32 & 8, 16, 32 & --\\
Training stages & 1 & 1 & 1 & 3\\
 
\bottomrule
\end{tabular}
\end{table}

\begin{table}[h]
\centering\footnotesize
\caption{\textbf{Settings shared by all sizes.}}
\label{tab:shared}
\begin{tabularx}{\textwidth}{@{}>{\raggedright\arraybackslash}p{4.3cm}>{\raggedright\arraybackslash}X@{}}
\toprule
Network & patch sizes 8, 16, 32 on one input grid of 32 values; head dimension 64; two heads without positions; four rotary frequencies carry detected periods; cross-series attention in every fourth block; no dropout\\
Output & 13 quantiles; three location--scale steps; copied sources: last cycle, 4-cycle mean, six calendar partners in two forms\\
Windows (steps) & \nWindowList\\
Tokens per step & \nBatchTokens\\
Draws & Simons-Pretrain \nShareSim\%, benchmark training split as in \cref{tab:recipe} (\nGiftShort\% of the windows up to 256 steps), remaining share over all other sources; mixing within a source \nSmixShare\% for sources below \nSmixLimit\ million points; repeated real segments in \nRepShare\% of the univariate rows; aggregation in \nAggShare\% of the draws\\
Hidden runs & in \nSpanShare\% of the rows, up to 512 steps\\
Loss & pinball loss in scaled units, targets clipped at $\pm\nLossClip$, weights as in \cref{eq:loss}\\
Optimiser & Muon on block matrices with ten times the AdamW rate; AdamW on the rest; weight decay \nWeightDecay; moving average \nEma; bf16\\
Schedule & \nWarmSteps\ warm-up steps, constant rate, linear decay over \nStepsDecay\ steps to about 1\% of the peak\\
\bottomrule
\end{tabularx}
\end{table}

During the training of Base, the ranking of copied periods for tokens inside the history used the visible part of the whole window. Tiny, Mini and Small were trained with the token-by-token ranking of the released code, which all four sizes use for inference. Forecast tokens are treated identically in both variants.

\section{Proof of Proposition 1}
\label{app:proof}

Write $\pi$ for the mirror $x\mapsto -x$ with an unchanged mask. We call a quantity \emph{even} if $\pi$ leaves it unchanged and \emph{odd} if $\pi$ changes its sign. Sums of quantities of one parity keep it; the product of two odd or two even quantities is even; the product of an even and an odd one is odd; an odd function such as $\operatorname{asinh}$, $\sinh$ or symmetric clipping keeps parity; any function of even quantities is even. We follow the computation from input to output.

\begin{lemma}[Inputs]
\label{lem:inputs}
$\mu_i$ is odd; $\sigma_i$, the detected periods, the selected lags and all misfits $\rho$ are even; the scaled values $z$ and all copied values are odd.
\end{lemma}
\begin{proof}
A running mean is linear in $x$, a running variance is quadratic. If the variance is numerically zero, $\sigma_i$ is replaced by $|\mu_i|$ or by 1, both even. The period test removes a linear trend, divides by a standard deviation, clips symmetrically and then uses only squared magnitudes of Fourier coefficients and the autocorrelation; all are quadratic in $x$. Periods and neighbouring lags are ranked by mean absolute errors $|x_t-x_{t-\tau}|$, which are even. Thus the \emph{positions} from which values are copied do not depend on the sign, and a copied value, a mean of copied values, or a copied value shifted by a mean difference is linear in $x$, hence odd. Misfits are ratios or logarithms of mean absolute or mean squared errors to a deviation, hence even. Finally $z=\operatorname{asinh}((x-\mu_i)/\sigma_i)$ is an odd function of an odd over an even quantity.
\end{proof}

\begin{lemma}[Embedding]
The first hidden state has the form $(a,b)$ with $a$ even and $b$ odd.
\end{lemma}
\begin{proof}
The input projection \texttt{EqProj} receives an odd vector $o$ (scaled values, scaled calendar partners, $\operatorname{asinh}(\mu_i/\sigma_i)$ and the scaled change of level) and an even vector $e$ (masks, the logarithmic change of scale and the share of observed points). With $n=[e,o\odot o]$, which is even, it returns
$W\big(\operatorname{SiLU}(G_1n+g_1)\odot(Uo)\big)+So$ as odd part and $W'\big(\operatorname{SiLU}(G_2n+g_2)\odot(U'n+u')\big)+S'n+s'$ as even part. The odd path has no bias. Embeddings of patch size and role are added to the even half only.
\end{proof}

\begin{lemma}[Blocks]
\label{lem:blocks}
If $h=(a,b)$ has an even first and an odd second half, so has the output of \texttt{EqLin}, of the normalisation, of both attention layers and of \texttt{EqMLP}, and hence of every block and of the whole network.
\end{lemma}
\begin{proof}
\emph{EqLin.} $W_\ev a$ is even, and $W_\od b$ is odd because the map has no bias.
\emph{Normalisation.} RMSNorm multiplies each coordinate by a fixed weight and by the inverse root mean square of all coordinates, which is even.
\emph{Attention.} Every head receives an even and an odd half of queries, keys and values. The rotation by position and phase acts on pairs of coordinates inside one half: the head dimension is 64, each half holds 16 pairs, and the angles depend on positions and even periods only. The logit $q_\ev^\top k_\ev+q_\od^\top k_\od$ is therefore a sum of products of equal parity, that is, even. Causal mask, group mask and softmax keep it even. The output of a head is a combination of values with even weights, so it has the parity of the values, half by half. It is multiplied by $\operatorname{sigmoid}(G\,\texttt{view}(h)+g)$, which is even because $\texttt{view}(h)=[a,b\odot b]$ is even, and passes one more \texttt{EqLin}. The argument is the same along time and across series.
\emph{EqMLP.} $\operatorname{SiLU}(G\,\texttt{view}(h))$ is even and multiplies $\texttt{EqLin}(h)$ coordinate by coordinate.
Residual sums add vectors with the same split.
\end{proof}

\begin{lemma}[Head]
Let $Z_\tau$ be the scaled quantiles of \cref{eq:head}. Then $Z_\tau(\pi x)=-Z_{1-\tau}(x)$, and $Z_\tau<Z_{\tau'}$ for $\tau<\tau'$.
\end{lemma}
\begin{proof}
The head is again an \texttt{EqProj}, so $c$ and $\beta_j$ are odd and $\alpha_j$ is even. For patches of 8 and 16 steps, several outputs per step are averaged, which keeps parity. Under $\pi$ we get $\hat z_{0.5}\mapsto -c$ and
\begin{equation*}
\hat z_{0.5+\delta_k}\;\mapsto\; -c+\sum_{j\le k}\operatorname{softplus}(\alpha_j-\beta_j) = -\,\hat z_{0.5-\delta_k}.
\end{equation*}
Since $\operatorname{softplus}>0$, neighbouring quantiles differ by a positive amount.
\end{proof}

\begin{lemma}[Memory]
The blending of \cref{eq:blend} keeps both properties.
\end{lemma}
\begin{proof}
The weights $w_r$ are a softmax over $g_r-\operatorname{softplus}(\gamma_r)\rho_r$. The scores $g_r$ are read from the even half of the state and $\rho_r$ is even, so the weights are even. The sources $s_r$ are odd, thus $\tilde c$ is odd. All quantiles are shifted by $\tilde c-c$, an odd quantity that does not depend on $\tau$; order and gaps are unchanged.
\end{proof}

\begin{lemma}[Location--scale update]
The three steps of the update keep both properties.
\end{lemma}
\begin{proof}
Each step replaces the unknown values of missing patches by the medians in raw units and recomputes running mean and standard deviation. If $(\mu,\sigma)$ is (odd, even) and the median is odd, then the inserted values are odd and the new pair is (odd, even) by the argument of \cref{lem:inputs}. By induction this holds after every step. Copied sources are rescaled with the new pair and stay odd. The final map $\hat z\mapsto \sinh(\hat z)\,\sigma+\mu$ is strictly increasing for $\sigma>0$, so order is kept, and it maps $-\hat z$ at $(-\mu,\sigma)$ to minus the value at $(\mu,\sigma)$. Values are clamped to $|\hat z|\le15$ before $\sinh$; outside that range distinct quantiles could coincide, which is why (ii) is stated inside it.
\end{proof}

\paragraph{Fusion and conclusion} For each patch size $P$ the quantiles in raw units satisfy (i) and (ii). The band $q_{0.8}-q_{0.2}$ is even because the mirror maps it to $-q_{0.2}+q_{0.8}$, so the weights of \cref{eq:fusion} are even and positive. A combination of ordered quantile vectors with common positive weights is ordered, and it satisfies (i) because the weights are the same for $x$ and $\pi x$. This proves \cref{prop:main}. \hfill$\square$

\paragraph{General rules} The trend rule adds and averages forecasts of $x$ and of its differences; differences are odd, medians are summed along the horizon while deviations from the median add in quadrature with their sign, which keeps parity and order, and the test for a trend uses even statistics. The block rule shifts all quantiles by an odd amount. Rounding to integers keeps (i) and weak order. Only the lower bound at zero breaks (i), and it applies to series that were never negative. For such series, forecasts of $x$ and $-x$ differ by up to \nEqClamp\ standard deviations in our check, as they should: a count has no mirror image.

\paragraph{Numerical check} The script behind \cref{fig:mirror} forecasts \nEqSeries\ series with \nEqHistory\ steps of history and a horizon of \nEqHorizon\ in 32-bit precision, once as they are and once mirrored, under \nEqChecks\ settings: one by one and in a group, hourly, daily with the trend rule, 15-minute with the block rule, and without the general rules. The deviation is $\nEqError$ in all of them.

\section{Data, licences and reproduction}
\label{app:data}

\paragraph{Terms} \Cref{tab:data} repeats what the providers state for each source. The Simons collection carries individual terms per set, listed in its notice file. The released weights are under Apache-2.0. The release contains no training data.

\paragraph{Overlap scan} For each source, every window of 16 consecutive values is standardised, rounded to two decimals and hashed, at two offsets. The same is done for the label windows of the benchmark. Windows that a cubic polynomial explains to 90\% or more are left out, because smooth pieces look alike everywhere. A source is inspected if hits exceed the level that unrelated series produce. In the 39 sets of Simons-Pretrain the highest rate was \nScanMax\%, at the level of chance.

\paragraph{Further measures}
\begin{itemize}
\item The training split of GIFT-Eval is cut before the validation region, for every series.
\item European air quality data start in \nEeaStart\ and leave out the United Kingdom.
\item Daily births in the pretraining data cover the years \nBirthsOurs, the benchmark covers \nBirthsBench.
\item Excluded by name: M5, Favorita, KDD Cup 2022, the load, wind and solar tracks of the Global Energy Forecasting Competitions, FRED-MD and the Tourism data.
\end{itemize}

\paragraph{Reproduction} The public repository holds the inference code, the per-configuration results of all sizes, and a check of every weight file against its SHA-256 value.
\begin{lstlisting}[language=bash]
git clone https://github.com/GuanqiaoChen/TydFlow.git && cd TydFlow
pip install -r requirements.txt
python evaluate.py --model base --data ./datasets/GiftEval --download
python evaluate.py --verify --data ./datasets/GiftEval    # checksums and two configurations
\end{lstlisting}
\begin{lstlisting}[language=Python]
from tydflow import load, forecast
model, _ = load("small", device="cuda")
q = forecast(model, [history], horizon=48, freq="h")    # deciles [series, 9, horizon, variates]
\end{lstlisting}

\section{All configurations}
\label{app:full}

{\scriptsize
\setlength{\tabcolsep}{4.2pt}
\begin{longtable}{@{}lllr@{\hskip 12pt}rrrr@{\hskip 14pt}rrrr@{}}
\caption{\textbf{MASE and CRPS of all four sizes on the \nNConfig\ GIFT-Eval configurations}, as raw values. $V$ is the number of variates. Bold marks the lowest value among the four sizes.}\label{tab:full}\\
\toprule
 & & & & \multicolumn{4}{c@{\hskip 14pt}}{MASE} & \multicolumn{4}{c}{CRPS}\\
\cmidrule(l{-1pt}r{12pt}){5-8}\cmidrule(l{-1pt}){9-12}
Data set & Step & Horizon & $V$ & Tiny & Mini & Small & Base & Tiny & Mini & Small & Base\\
\midrule
\endfirsthead
\toprule
 & & & & \multicolumn{4}{c@{\hskip 14pt}}{MASE} & \multicolumn{4}{c}{CRPS}\\
\cmidrule(l{-1pt}r{12pt}){5-8}\cmidrule(l{-1pt}){9-12}
Data set & Step & Horizon & $V$ & Tiny & Mini & Small & Base & Tiny & Mini & Small & Base\\
\midrule
\endhead
\bottomrule
\endfoot
\multicolumn{12}{l}{\cellcolor{slate!10}\textsf{\bfseries Econ/Fin}\rule{0pt}{9pt}}\\*
m4\_daily & D & short & 1 & 3.157 & 3.122 & 3.143 & \textbf{3.093} & \textbf{0.020} & \textbf{0.020} & 0.021 & \textbf{0.020}\\
m4\_hourly & H & short & 1 & 0.679 & 0.653 & 0.641 & \textbf{0.623} & 0.021 & \textbf{0.019} & \textbf{0.019} & \textbf{0.019}\\
m4\_monthly & M & short & 1 & 0.870 & 0.864 & \textbf{0.857} & 0.862 & 0.086 & \textbf{0.085} & \textbf{0.085} & \textbf{0.085}\\
m4\_quarterly & Q & short & 1 & 1.085 & 1.082 & 1.080 & \textbf{1.077} & \textbf{0.071} & \textbf{0.071} & \textbf{0.071} & \textbf{0.071}\\
m4\_weekly & W & short & 1 & 1.928 & 1.931 & 1.919 & \textbf{1.853} & 0.036 & 0.036 & 0.036 & \textbf{0.035}\\
m4\_yearly & A & short & 1 & 2.988 & 2.990 & 3.011 & \textbf{2.962} & 0.104 & 0.104 & 0.104 & \textbf{0.103}\\
\multicolumn{12}{l}{\cellcolor{slate!10}\textsf{\bfseries Energy}\rule{0pt}{9pt}}\\*
electricity & 15T & long & 1 & 0.811 & 0.801 & 0.796 & \textbf{0.791} & 0.066 & 0.065 & 0.065 & \textbf{0.064}\\
electricity & 15T & medium & 1 & 0.766 & 0.753 & 0.742 & \textbf{0.736} & 0.066 & 0.064 & 0.064 & \textbf{0.063}\\
electricity & 15T & short & 1 & 0.842 & 0.794 & 0.769 & \textbf{0.744} & 0.070 & 0.065 & 0.063 & \textbf{0.060}\\
electricity & D & short & 1 & 1.347 & 1.323 & 1.314 & \textbf{1.307} & 0.053 & \textbf{0.052} & \textbf{0.052} & \textbf{0.052}\\
electricity & H & long & 1 & 1.060 & 1.034 & 1.033 & \textbf{1.007} & 0.074 & 0.071 & 0.072 & \textbf{0.069}\\
electricity & H & medium & 1 & 0.990 & 0.972 & 0.968 & \textbf{0.948} & 0.069 & 0.067 & 0.067 & \textbf{0.065}\\
electricity & H & short & 1 & 0.834 & 0.781 & 0.756 & \textbf{0.725} & 0.056 & 0.051 & 0.049 & \textbf{0.047}\\
electricity & W & short & 1 & 1.310 & 1.295 & 1.297 & \textbf{1.267} & 0.045 & 0.045 & 0.046 & \textbf{0.044}\\
ett1 & 15T & long & 7 & 0.982 & 0.982 & \textbf{0.967} & 0.992 & 0.223 & 0.221 & \textbf{0.219} & 0.229\\
ett1 & 15T & medium & 7 & 0.963 & 0.966 & \textbf{0.952} & 0.970 & 0.222 & 0.222 & \textbf{0.220} & 0.225\\
ett1 & 15T & short & 7 & 0.656 & \textbf{0.649} & 0.656 & 0.653 & 0.150 & \textbf{0.148} & 0.152 & 0.149\\
ett1 & D & short & 7 & 1.668 & 1.680 & 1.671 & \textbf{1.654} & 0.283 & 0.284 & 0.284 & \textbf{0.277}\\
ett1 & H & long & 7 & 1.377 & 1.378 & 1.367 & \textbf{1.293} & 0.266 & 0.266 & 0.266 & \textbf{0.255}\\
ett1 & H & medium & 7 & 1.288 & 1.286 & 1.278 & \textbf{1.220} & 0.254 & 0.252 & 0.252 & \textbf{0.244}\\
ett1 & H & short & 7 & 0.814 & 0.822 & \textbf{0.809} & 0.815 & 0.176 & 0.178 & \textbf{0.175} & 0.180\\
ett1 & W & short & 7 & 1.483 & \textbf{1.465} & 1.526 & 1.488 & 0.249 & \textbf{0.245} & 0.255 & 0.246\\
ett2 & 15T & long & 7 & 0.856 & 0.854 & 0.858 & \textbf{0.850} & \textbf{0.088} & 0.089 & 0.089 & \textbf{0.088}\\
ett2 & 15T & medium & 7 & 0.828 & 0.823 & 0.827 & \textbf{0.814} & 0.085 & 0.084 & 0.085 & \textbf{0.083}\\
ett2 & 15T & short & 7 & 0.714 & 0.709 & 0.698 & \textbf{0.694} & 0.061 & 0.060 & \textbf{0.059} & \textbf{0.059}\\
ett2 & D & short & 7 & 1.252 & 1.224 & 1.267 & \textbf{1.178} & 0.090 & 0.089 & 0.091 & \textbf{0.086}\\
ett2 & H & long & 7 & 1.024 & 1.029 & 1.027 & \textbf{1.009} & 0.104 & 0.103 & 0.103 & \textbf{0.101}\\
ett2 & H & medium & 7 & \textbf{1.014} & 1.045 & 1.031 & 1.029 & \textbf{0.103} & 0.105 & 0.104 & 0.104\\
ett2 & H & short & 7 & 0.718 & 0.718 & 0.712 & \textbf{0.705} & 0.062 & 0.062 & 0.062 & \textbf{0.061}\\
ett2 & W & short & 7 & 0.831 & 0.760 & 0.807 & \textbf{0.723} & 0.089 & \textbf{0.083} & 0.087 & 0.085\\
solar & 10T & long & 1 & 0.791 & 0.781 & \textbf{0.780} & 0.837 & 0.291 & 0.292 & \textbf{0.289} & 0.302\\
solar & 10T & medium & 1 & 0.794 & 0.790 & \textbf{0.771} & 0.813 & 0.294 & 0.295 & \textbf{0.286} & 0.296\\
solar & 10T & short & 1 & 0.659 & 0.689 & \textbf{0.651} & 0.688 & 0.326 & 0.337 & \textbf{0.318} & 0.333\\
solar & D & short & 1 & 0.972 & \textbf{0.958} & 0.964 & 0.960 & 0.269 & 0.270 & \textbf{0.267} & 0.273\\
solar & H & long & 1 & 0.903 & 0.900 & \textbf{0.876} & 0.917 & 0.316 & 0.317 & \textbf{0.299} & 0.314\\
solar & H & medium & 1 & 0.851 & 0.855 & \textbf{0.839} & 0.898 & 0.310 & 0.315 & \textbf{0.301} & 0.316\\
solar & H & short & 1 & 0.826 & 0.827 & \textbf{0.820} & 0.833 & 0.302 & 0.308 & \textbf{0.300} & 0.301\\
solar & W & short & 1 & \textbf{1.199} & 1.284 & 1.219 & 1.200 & \textbf{0.159} & 0.173 & 0.163 & 0.162\\
\multicolumn{12}{l}{\cellcolor{slate!10}\textsf{\bfseries Healthcare}\rule{0pt}{9pt}}\\*
covid\_deaths & D & short & 1 & 30.875 & \textbf{30.043} & 31.059 & 30.115 & 0.027 & 0.029 & 0.028 & \textbf{0.021}\\
hospital & M & short & 1 & 0.740 & 0.738 & 0.737 & \textbf{0.732} & 0.049 & 0.049 & 0.049 & \textbf{0.048}\\
us\_births & D & short & 1 & 0.327 & 0.311 & 0.292 & \textbf{0.285} & 0.017 & 0.016 & 0.015 & \textbf{0.014}\\
us\_births & M & short & 1 & 0.469 & 0.481 & 0.473 & \textbf{0.417} & 0.010 & 0.010 & 0.010 & \textbf{0.009}\\
us\_births & W & short & 1 & 0.995 & 0.968 & 0.936 & \textbf{0.889} & 0.012 & 0.012 & \textbf{0.011} & \textbf{0.011}\\
\multicolumn{12}{l}{\cellcolor{slate!10}\textsf{\bfseries Nature}\rule{0pt}{9pt}}\\*
jena\_weather & 10T & long & 21 & 0.625 & 0.619 & 0.590 & \textbf{0.576} & 0.048 & 0.048 & 0.046 & \textbf{0.045}\\
jena\_weather & 10T & medium & 21 & 0.573 & 0.559 & 0.558 & \textbf{0.544} & 0.046 & 0.046 & 0.045 & \textbf{0.044}\\
jena\_weather & 10T & short & 21 & \textbf{0.246} & 0.250 & 0.252 & 0.254 & \textbf{0.026} & 0.028 & 0.029 & 0.028\\
jena\_weather & D & short & 21 & 1.015 & 0.984 & 0.998 & \textbf{0.971} & \textbf{0.044} & \textbf{0.044} & 0.045 & \textbf{0.044}\\
jena\_weather & H & long & 21 & 0.855 & 0.847 & \textbf{0.798} & 0.803 & 0.053 & 0.054 & \textbf{0.050} & \textbf{0.050}\\
jena\_weather & H & medium & 21 & 0.762 & 0.734 & \textbf{0.715} & \textbf{0.715} & 0.050 & 0.050 & 0.049 & \textbf{0.047}\\
jena\_weather & H & short & 21 & 0.509 & 0.502 & 0.491 & \textbf{0.482} & 0.039 & 0.039 & 0.039 & \textbf{0.038}\\
kdd\_cup\_2018 & D & short & 1 & \textbf{1.195} & 1.200 & 1.209 & 1.210 & \textbf{0.373} & 0.374 & 0.377 & \textbf{0.373}\\
kdd\_cup\_2018 & H & long & 1 & 0.996 & \textbf{0.992} & 0.998 & 1.003 & 0.437 & \textbf{0.434} & 0.437 & 0.442\\
kdd\_cup\_2018 & H & medium & 1 & \textbf{1.036} & \textbf{1.036} & 1.042 & 1.076 & 0.426 & \textbf{0.425} & 0.428 & 0.446\\
kdd\_cup\_2018 & H & short & 1 & \textbf{0.892} & 0.896 & 0.902 & 0.942 & \textbf{0.361} & \textbf{0.361} & 0.366 & 0.384\\
saugeen & D & short & 1 & \textbf{2.715} & 2.800 & 2.834 & 2.721 & \textbf{0.326} & 0.332 & 0.340 & 0.331\\
saugeen & M & short & 1 & 0.732 & \textbf{0.726} & 0.731 & 0.727 & 0.293 & 0.291 & 0.290 & \textbf{0.286}\\
saugeen & W & short & 1 & 1.193 & 1.170 & \textbf{1.141} & 1.154 & 0.350 & 0.347 & \textbf{0.338} & 0.340\\
temperature\_rain & D & short & 1 & \textbf{1.334} & 1.335 & 1.340 & 1.341 & 0.543 & 0.540 & 0.541 & \textbf{0.539}\\
\multicolumn{12}{l}{\cellcolor{slate!10}\textsf{\bfseries Sales}\rule{0pt}{9pt}}\\*
car\_parts & M & short & 1 & 0.803 & \textbf{0.802} & 0.805 & 0.813 & \textbf{0.894} & 0.895 & 0.897 & 0.914\\
hierarchical\_sales & D & short & 1 & \textbf{0.732} & 0.733 & 0.735 & 0.737 & 0.564 & \textbf{0.563} & 0.566 & 0.566\\
hierarchical\_sales & W & short & 1 & 0.703 & 0.699 & \textbf{0.696} & 0.699 & 0.332 & 0.331 & \textbf{0.329} & 0.332\\
restaurant & D & short & 1 & 0.679 & 0.675 & 0.674 & \textbf{0.669} & 0.255 & 0.253 & 0.253 & \textbf{0.251}\\
\multicolumn{12}{l}{\cellcolor{slate!10}\textsf{\bfseries Transport}\rule{0pt}{9pt}}\\*
loop\_seattle & 5T & long & 1 & 0.714 & 0.707 & 0.703 & \textbf{0.699} & 0.063 & 0.063 & \textbf{0.062} & \textbf{0.062}\\
loop\_seattle & 5T & medium & 1 & 0.692 & 0.690 & 0.682 & \textbf{0.672} & 0.061 & 0.061 & 0.060 & \textbf{0.059}\\
loop\_seattle & 5T & short & 1 & 0.516 & 0.509 & 0.503 & \textbf{0.494} & 0.044 & 0.043 & 0.043 & \textbf{0.042}\\
loop\_seattle & D & short & 1 & 0.873 & 0.873 & 0.861 & \textbf{0.845} & 0.042 & 0.042 & 0.042 & \textbf{0.040}\\
loop\_seattle & H & long & 1 & 0.871 & 0.872 & 0.865 & \textbf{0.863} & 0.060 & 0.060 & \textbf{0.059} & \textbf{0.059}\\
loop\_seattle & H & medium & 1 & 0.905 & 0.903 & 0.898 & \textbf{0.880} & 0.063 & 0.064 & 0.063 & \textbf{0.061}\\
loop\_seattle & H & short & 1 & 0.777 & 0.771 & 0.718 & \textbf{0.711} & 0.054 & 0.054 & \textbf{0.049} & \textbf{0.049}\\
m\_dense & D & short & 1 & 0.608 & 0.593 & 0.584 & \textbf{0.573} & 0.056 & 0.055 & 0.053 & \textbf{0.052}\\
m\_dense & H & long & 1 & 0.587 & 0.566 & \textbf{0.555} & 0.566 & 0.092 & 0.089 & \textbf{0.087} & 0.089\\
m\_dense & H & medium & 1 & 0.611 & 0.594 & \textbf{0.576} & 0.579 & 0.097 & 0.095 & \textbf{0.092} & \textbf{0.092}\\
m\_dense & H & short & 1 & 0.631 & 0.617 & 0.611 & \textbf{0.603} & 0.097 & \textbf{0.095} & 0.096 & \textbf{0.095}\\
sz\_taxi & 15T & long & 1 & 0.501 & \textbf{0.500} & \textbf{0.500} & 0.505 & 0.194 & \textbf{0.193} & 0.194 & 0.197\\
sz\_taxi & 15T & medium & 1 & 0.533 & 0.532 & 0.532 & \textbf{0.530} & 0.200 & \textbf{0.199} & 0.200 & \textbf{0.199}\\
sz\_taxi & 15T & short & 1 & 0.542 & 0.542 & 0.542 & \textbf{0.540} & \textbf{0.199} & \textbf{0.199} & \textbf{0.199} & \textbf{0.199}\\
sz\_taxi & H & short & 1 & 0.560 & 0.559 & 0.559 & \textbf{0.558} & 0.135 & \textbf{0.134} & \textbf{0.134} & \textbf{0.134}\\
\multicolumn{12}{l}{\cellcolor{slate!10}\textsf{\bfseries Web/CloudOps}\rule{0pt}{9pt}}\\*
bitbrains\_fast\_storage & 5T & long & 2 & 0.860 & 0.848 & 0.851 & \textbf{0.844} & 0.704 & \textbf{0.679} & 0.701 & 0.699\\
bitbrains\_fast\_storage & 5T & medium & 2 & 0.950 & 0.939 & 0.935 & \textbf{0.929} & 0.630 & \textbf{0.602} & 0.609 & 0.626\\
bitbrains\_fast\_storage & 5T & short & 2 & 0.664 & 0.652 & 0.652 & \textbf{0.646} & 0.366 & \textbf{0.359} & 0.363 & 0.363\\
bitbrains\_fast\_storage & H & short & 2 & 0.973 & 0.989 & 0.963 & \textbf{0.909} & 0.599 & \textbf{0.590} & 0.619 & 0.606\\
bitbrains\_rnd & 5T & long & 2 & 3.263 & 3.261 & 3.251 & \textbf{3.245} & 0.593 & 0.613 & \textbf{0.570} & 0.581\\
bitbrains\_rnd & 5T & medium & 2 & 4.341 & 4.330 & 4.331 & \textbf{4.322} & 0.574 & \textbf{0.562} & 0.569 & 0.578\\
bitbrains\_rnd & 5T & short & 2 & 1.610 & 1.600 & \textbf{1.593} & 1.594 & 0.376 & 0.375 & 0.376 & \textbf{0.362}\\
bitbrains\_rnd & H & short & 2 & 5.815 & 5.806 & 5.797 & \textbf{5.787} & 0.574 & \textbf{0.569} & 0.594 & 0.586\\
bizitobs\_application & 10S & long & 2 & 3.261 & \textbf{3.175} & 3.222 & 3.240 & \textbf{0.052} & \textbf{0.052} & 0.053 & 0.054\\
bizitobs\_application & 10S & medium & 2 & 2.435 & \textbf{2.317} & 2.344 & 2.395 & 0.038 & \textbf{0.036} & 0.037 & 0.038\\
bizitobs\_application & 10S & short & 2 & 1.093 & 1.008 & 1.033 & \textbf{0.992} & 0.011 & \textbf{0.010} & \textbf{0.010} & \textbf{0.010}\\
bizitobs\_l2c & 5T & long & 7 & 0.459 & 0.449 & 0.476 & \textbf{0.420} & 0.199 & 0.193 & 0.208 & \textbf{0.183}\\
bizitobs\_l2c & 5T & medium & 7 & 0.447 & 0.445 & 0.460 & \textbf{0.410} & 0.186 & 0.183 & 0.190 & \textbf{0.167}\\
bizitobs\_l2c & 5T & short & 7 & 0.237 & 0.225 & 0.229 & \textbf{0.223} & 0.064 & 0.060 & 0.061 & \textbf{0.059}\\
bizitobs\_l2c & H & long & 7 & 0.542 & 0.539 & 0.545 & \textbf{0.537} & 0.247 & \textbf{0.245} & 0.246 & 0.246\\
bizitobs\_l2c & H & medium & 7 & \textbf{0.456} & \textbf{0.456} & 0.475 & 0.460 & \textbf{0.215} & \textbf{0.215} & 0.222 & 0.218\\
bizitobs\_l2c & H & short & 7 & 0.400 & 0.386 & 0.386 & \textbf{0.370} & 0.173 & 0.167 & 0.169 & \textbf{0.159}\\
bizitobs\_service & 10S & long & 2 & 1.291 & \textbf{1.281} & 1.305 & 1.304 & \textbf{0.051} & \textbf{0.051} & 0.052 & 0.053\\
bizitobs\_service & 10S & medium & 2 & 1.000 & 0.982 & 0.983 & \textbf{0.979} & \textbf{0.019} & 0.020 & 0.020 & \textbf{0.019}\\
bizitobs\_service & 10S & short & 2 & 0.728 & 0.711 & 0.701 & \textbf{0.696} & 0.011 & \textbf{0.010} & \textbf{0.010} & 0.011\\
 
\end{longtable}}

\end{document}